\pdfoutput=1
\documentclass[10pt,a4paper]{article}

\usepackage[utf8]{inputenc}
\usepackage[T1]{fontenc}
\usepackage{lmodern}

\usepackage[margin=1.82cm,top=1.58cm,bottom=1.58cm]{geometry}
\usepackage{microtype}
\usepackage{setspace}
\usepackage{amsmath,amssymb}

\usepackage{graphicx}
\usepackage[dvipsnames,table]{xcolor}
\usepackage{tikz}
\usetikzlibrary{arrows.meta,positioning,shapes.geometric,fit,backgrounds,calc,decorations.pathreplacing}

\usepackage{booktabs}
\usepackage{tabularx}
\usepackage{array}
\usepackage{enumitem}
\usepackage[font=small,labelfont=bf,labelsep=period,skip=6pt]{caption}
\usepackage[nobottomtitles*]{titlesec}
\usepackage{placeins}

\usepackage[numbers,sort&compress]{natbib}
\usepackage[hidelinks,colorlinks=true,linkcolor=awLink,citecolor=awLink,urlcolor=awLink]{hyperref}
\usepackage{url}

\definecolor{awLink}{HTML}{1F3B5C}
\definecolor{awNavy}{HTML}{1F2937}
\definecolor{awNavySoft}{HTML}{F7F7F8}
\definecolor{awTeal}{HTML}{3B5568}
\definecolor{awTealSoft}{HTML}{F6F8F9}
\definecolor{awArtery}{HTML}{B91C1C}
\definecolor{awArterySoft}{HTML}{FDECEC}
\definecolor{awVein}{HTML}{1D4ED8}
\definecolor{awVeinSoft}{HTML}{EBF2FE}
\definecolor{awSlate}{HTML}{52525B}
\definecolor{awSlateLight}{HTML}{FAFAFA}
\definecolor{awBorder}{HTML}{D4D4D8}
\definecolor{awAmber}{HTML}{785226}
\definecolor{awAmberSoft}{HTML}{FBF9F4}
\definecolor{awAmberLine}{HTML}{9E7340}
\definecolor{awGreen}{HTML}{2D5A43}
\definecolor{awGreenSoft}{HTML}{F5F8F6}

\titleformat{\section}
  {\large\bfseries}
  {\thesection}{0.7em}{}
\titlespacing*{\section}{0pt}{13pt}{4.5pt}

\titleformat{\subsection}
  {\normalsize\bfseries}
  {\thesubsection}{0.6em}{}
\titlespacing*{\subsection}{0pt}{9.5pt}{3pt}

\let\aworigus\_

\newcommand{\tcode}[1]{{\ttfamily\def\_{\aworigus\hspace{0pt}}#1}}
\newcommand{\rowsep}{\arrayrulecolor{awBorder}\specialrule{0.4pt}{3.8pt}{3.8pt}\arrayrulecolor{black}}
\newcommand{\rowseptight}{\arrayrulecolor{awBorder}\specialrule{0.35pt}{2.7pt}{2.7pt}\arrayrulecolor{black}}
\newcolumntype{L}[1]{>{\raggedright\arraybackslash}p{#1}}
\newcolumntype{R}[1]{>{\raggedleft\arraybackslash}p{#1}}
\newcolumntype{C}[1]{>{\centering\arraybackslash}p{#1}}
\newcolumntype{Y}{>{\raggedright\arraybackslash}X}

\begin{document}

{\centering
  {\fontsize{16.5}{20.5}\selectfont\bfseries
  AutoMorph-Wide Technical Report: See Wider and Earlier in Ultra-Widefield Retinal Image Analysis\par}
  \vspace{6pt}
  {\normalsize HORIZON Healthcare\par}
  \vspace{1.5pt}
  {\small\color{awSlate} December 2026 \textperiodcentered\ Contact: Yukun~Zhou (\href{mailto:yukun.zhou@ucl.ac.uk}{\color{awSlate}yukun.zhou@ucl.ac.uk})\par}
}

\vspace{6pt}
\noindent\hspace*{0.025\linewidth}\begin{minipage}{0.95\linewidth}
  {\color{awBorder}\hrule height 0.5pt}
  \vspace{5pt}
  {\centering\small\bfseries Abstract\par}
  \vspace{2pt}
  \setstretch{1.06}\small
  Quantitative analysis of retinal morphology is well established for conventional $30^\circ$--$45^\circ$ colour fundus photography (CFP). Ultra-widefield (UWF) retinal imaging expands the field of view to roughly $200^\circ$, but downscaling higher native resolutions, distinct colour characteristics, longer vessel trees, and peripheral framing limit the direct transfer of CFP pipelines. AutoMorph-Wide is an automated AI pipeline developed for UWF retinal image analysis. From raw UWF images, it performs preprocessing, quality grading, retinal vessel and optic-disc segmentation, artery and vein identification, and extraction of 12 vascular feature families (7 core, 5 optional) across full-image, central, mid-, and far-peripheral regions. In internal cross-validation, the pipeline achieves a vessel Dice of 0.865 and an optic-disc Dice of 0.926. Evaluated out of the box on the public Zeiss CLARUS dataset (PUWF-AV), it reaches a vessel Dice of 0.799 (0.921 with 2-px tolerance), artery/vein Dice scores of 0.761 and 0.778, and 95.4\% gated artery/vein accuracy on detected vessels. Independent re-runs yield $>99.99\%$ pixel agreement on vessel and artery/vein outputs; on identical masks, fractal-dimension and central-calibre calculations match AutoMorph to floating-point precision. In large-scale repeatability testing across 37,130 unique eyes, 252 vascular features showed good-to-excellent agreement (primary same-day \emph{good--good}, $n=10{,}135$: median ICC 0.783, IQR 0.727--0.835; strictly centred, $n=7{,}403$: 0.806; regional vessel density 0.856--0.889; whole-image tortuosity 0.916), remaining consistent across 8--30~day visits ($n=2{,}315$: median ICC 0.759) and same-capture RG--RGB exports ($n=6{,}361$: median ICC 0.843).\par
  \vspace{5pt}
  {\color{awBorder}\hrule height 0.5pt}
\end{minipage}\par
\vspace{6pt}
\begin{figure}[!htbp]
\centering
\includegraphics[width=0.95\linewidth]{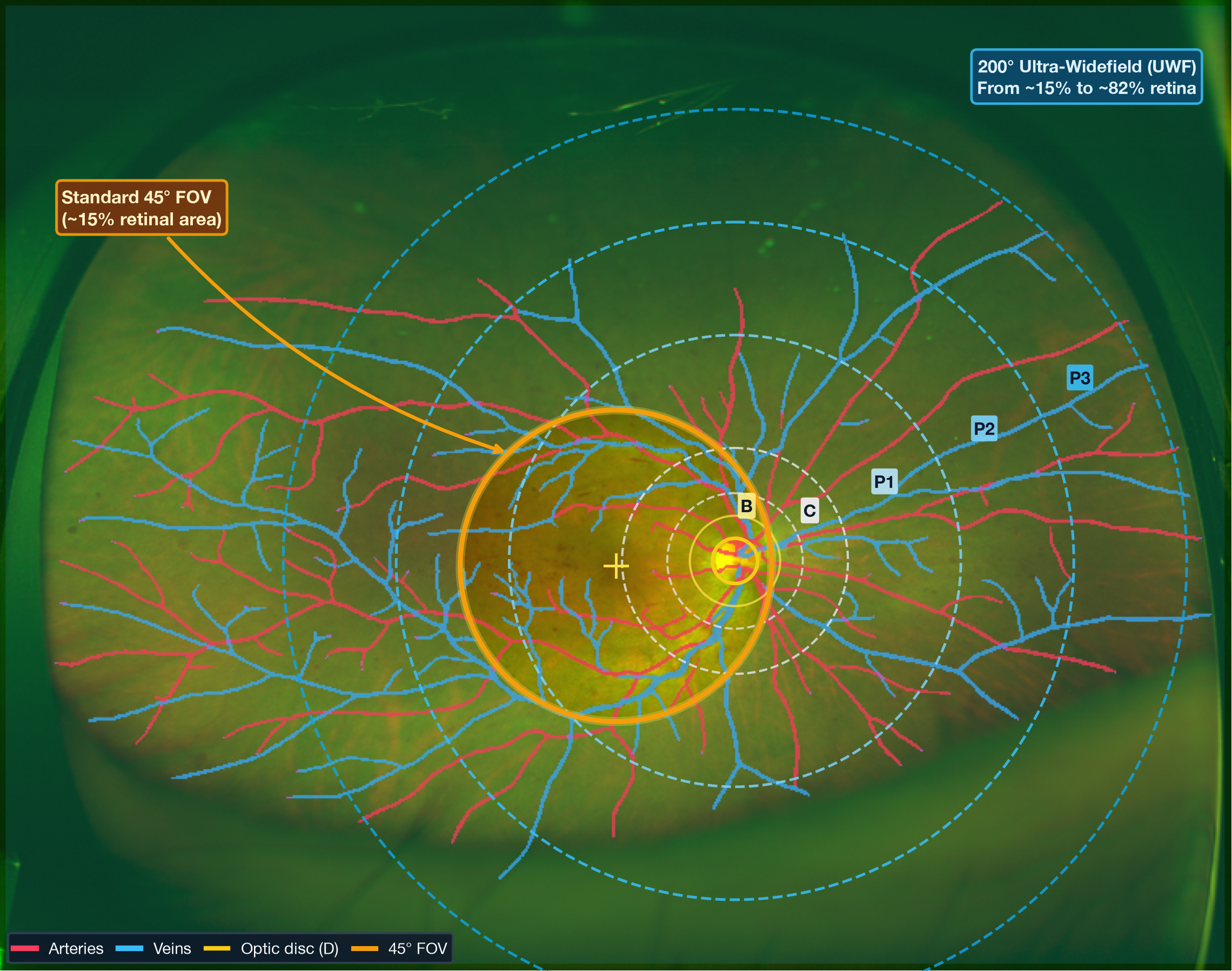}
\caption{Expanding retinal vascular phenotyping from conventional $45^\circ$ fundus photography to $200^\circ$ ultra-widefield (UWF) imaging. Overlaid on an illustrative UWF scan with AutoMorph-Wide artery (red), vein (blue), and optic-disc ($D$, yellow) segmentations, a standard fovea-centred $45^\circ$ field of view (orange circle; $\sim$15\% of retinal area) captures only the posterior pole, whereas $200^\circ$ UWF imaging ($\sim$82\% of retinal area) enables concentric optic-disc-scaled quantification from central (\tcode{B}, \tcode{C}) through mid- and far-peripheral (\tcode{P1}--\tcode{P3}) zones.}
\label{fig:uwf_fov}
\end{figure}
\clearpage

\section{Introduction}
\label{sec:intro}

Ultra-widefield (UWF) retinal imaging captures roughly $200^\circ$ of the ocular fundus in a single non-mydriatic acquisition, covering approximately 82\% of the retinal surface compared with a small posterior-pole fraction ($\sim$15\%) in conventional $30^\circ$--$45^\circ$ colour fundus photography (CFP)~\citep{quinn2019peripheral} (Figure~\ref{fig:uwf_fov}). Expanding beyond the posterior pole does not merely enlarge the imaged area; it enables spatially stratified vascular biomarkers extending from central zones (\tcode{B}, \tcode{C}) into mid- and far-peripheral zones (\tcode{P1}--\tcode{P3}) beyond standard CFP (Section~\ref{sec:biomarkers}). Because distal arteriolar and venular trees and peripheral microvascular beds are often among the earliest sites of capillary dropout, hypoperfusion, and microvascular remodelling, peripheral regions may hold earlier or stronger vascular pathology signals than the posterior pole alone---motivating wide-field analysis as a hypothesis for earlier detection. Prior UWF studies have linked predominantly peripheral lesions to diabetic retinopathy progression~\citep{silva2015peripheral,marcus2022protocolaa}, and peripheral retinal features to neurodegenerative disease~\citep{csincsik2018peripheral,joseph2024uwf} and hypertension and cardiometabolic risk~\citep{robertson2020uwf,wang2026uwf}.

While AutoMorph~\citep{zhou2022automorph} established a widely adopted pipeline for CFP retinal vascular quantification, directly applying CFP pipelines to UWF scans encounters four major barriers:
\begin{enumerate}[leftmargin=1.5em, itemsep=0.6pt, topsep=0.5pt]
  \item \textbf{Loss of fine peripheral vessels:} shrinking native UWF scans ($2600\times 2048$ to $4000\times 4000$~pixels) to typical CFP sizes blurs thin distal branches and distorts vessel calibre estimates.
  \item \textbf{Imaging modality shift:} red/green scanning-laser ophthalmoscope (SLO) pseudocolour images differ markedly in colour distribution from white-light CFP photographs, degrading classifiers and segmenters trained solely on CFP.
  \item \textbf{Complex crossings along long vessel trees:} wide-field arterial and venous trees span thousands of pixels with frequent arteriovenous crossings where purely local classifiers tend to flip artery and vein labels mid-branch.
  \item \textbf{Peripheral framing and occlusion:} extending measurements into far-peripheral regions introduces camera borders, eyelid and eyelash shadows, and wide-field projection distortion that require transparent coverage reporting and explicit handling of missing data.
\end{enumerate}

AutoMorph-Wide addresses these challenges in a single automated pipeline built for UWF cohorts. It standardizes input geometry, screens out ungradable (\emph{bad}) captures prior to segmentation, produces vessel, optic-disc, and artery/vein (A/V) masks, and reports central-to-peripheral vascular measurements with explicit status flags. Alongside segmentation accuracy and zero-shot external validation, this report quantifies large-scale test--retest repeatability across same-day, inter-device, and short-interval Optos cohorts to evaluate measurement stability for longitudinal and early-signal discovery studies.

\section{Pipeline Capabilities and Workflow}
\label{sec:capabilities}

\begin{figure}[htbp]
  \centering
  \resizebox{\linewidth}{!}{%
  \begin{tikzpicture}[
    font=\sffamily\footnotesize,
    arr/.style={-{Latex[length=2.1mm,width=1.5mm]}, line width=0.75pt, color=awNavy},
    darr/.style={-{Latex[length=1.9mm,width=1.35mm]}, line width=0.65pt, dashed, color=awSlate},
    stglbl/.style={font=\sffamily\scriptsize\bfseries\color{awNavy}, anchor=west, inner sep=0pt}
  ]

  \draw[draw=awNavy!75, fill=white, rounded corners=2pt, line width=0.65pt] (0.00,-0.64) rectangle (3.05,0.64);
  \node[align=center, inner sep=0pt] at (1.525,0) {
    \textbf{Raw UWF Scan}\\[2pt]
    {\scriptsize\color{awSlate} RGB fundus image}
  };

  \draw[draw=awNavy!75, fill=white, rounded corners=2pt, line width=0.65pt] (3.70,-0.64) rectangle (6.84,0.64);
  \node[align=center, inner sep=0pt] at (5.27,0) {
    \textbf{Standardization}\\[2pt]
    {\scriptsize\color{awSlate} Crop, pad \& resize}
  };

  \draw[draw=awNavy!75, fill=white, rounded corners=2pt, line width=0.65pt] (7.34,-0.64) rectangle (10.48,0.64);
  \node[align=center, inner sep=0pt] at (8.91,0) {
    \textbf{Quality Grading}\\[2pt]
    {\scriptsize\color{awSlate} \emph{good} / \emph{usable} / \emph{bad}}
  };

  \draw[draw=awNavy!75, fill=awSlateLight, line width=0.65pt, line join=round]
    (10.96,0) -- (12.34,0.68) -- (13.72,0) -- (12.34,-0.68) -- cycle;
  \node[align=center, inner sep=0pt, font=\sffamily\footnotesize\bfseries] at (12.34,0) {
    Gradable?
  };

  \draw[draw=awSlate!80, fill=awSlateLight, rounded corners=2pt, line width=0.65pt, dashed] (14.32,-0.64) rectangle (17.20,0.64);
  \node[align=center, inner sep=0pt] at (15.76,0) {
    \textbf{Screened Out}\\[2pt]
    {\scriptsize\color{awSlate} Skip segmentation}
  };

  \draw[arr] (3.05,0) -- (3.70,0);
  \draw[arr] (6.84,0) -- (7.34,0);
  \draw[arr] (10.48,0) -- (10.96,0);
  \draw[arr] (13.72,0) -- node[above=2.5pt, font=\sffamily\scriptsize\bfseries\color{awSlate}]{No} (14.32,0);

  \draw[draw=awSlate!55, fill=awTealSoft, rounded corners=2.5pt, line width=0.65pt] (3.70,-3.72) rectangle (17.20,-1.36);
  \node[stglbl] at (3.98,-1.76) {Stage 2: Automated segmentation};

  \draw[draw=awNavy!65, fill=white, rounded corners=2pt, line width=0.6pt] (3.98,-3.44) rectangle (8.04,-2.20);
  \node[align=center, inner sep=0pt] at (6.01,-2.82) {
    \textbf{Retinal Vessels}\\[2pt]
    {\scriptsize\color{awSlate} Binary vessel mask}
  };

  \draw[draw=awNavy!65, fill=white, rounded corners=2pt, line width=0.6pt] (8.42,-3.44) rectangle (12.48,-2.20);
  \node[align=center, inner sep=0pt] at (10.45,-2.82) {
    \textbf{Optic Disc}\\[2pt]
    {\scriptsize\color{awSlate} Disc mask \& diameter}
  };

  \draw[draw=awNavy!65, fill=white, rounded corners=2pt, line width=0.6pt] (12.86,-3.44) rectangle (16.92,-2.20);
  \node[align=center, inner sep=0pt] at (14.89,-2.82) {
    \textbf{Arteries \& Veins}\\[2pt]
    {\scriptsize\color{awSlate} A/V \& crossing labels}
  };

  \draw[arr] (12.34,-0.68) -- node[pos=0.48, right=3pt, font=\sffamily\scriptsize\color{awNavy}]{\textbf{Yes} (\emph{good}/\emph{usable})} (12.34,-1.36);

  \draw[draw=awSlate!80, fill=white, rounded corners=2pt, line width=0.65pt, dashed] (0.00,-3.32) rectangle (3.05,-1.76);
  \node[align=center, inner sep=0pt] at (1.525,-2.54) {
    \textbf{Optional Inputs}\\[2.5pt]
    {\scriptsize\color{awSlate} $\bullet$ Fovea \& eye side}\\
    {\scriptsize\color{awSlate} $\bullet$ Custom field mask}
  };

  \draw[draw=awSlate!55, fill=awNavySoft, rounded corners=2.5pt, line width=0.65pt] (3.70,-6.76) rectangle (17.20,-4.40);
  \node[stglbl] at (3.98,-4.80) {Stage 3: Vascular measurement};

  \draw[draw=awNavy!65, fill=white, rounded corners=2pt, line width=0.6pt] (3.98,-6.48) rectangle (8.04,-5.24);
  \node[align=center, inner sep=0pt] at (6.01,-5.86) {
    \textbf{Vessel Classes}\\[2pt]
    {\scriptsize\color{awSlate} Total $\cdot$ Artery $\cdot$ Vein}
  };

  \draw[draw=awNavy!65, fill=white, rounded corners=2pt, line width=0.6pt] (8.42,-6.48) rectangle (12.48,-5.24);
  \node[align=center, inner sep=0pt] at (10.45,-5.86) {
    \textbf{Wide-Field Regions}\\[2pt]
    {\scriptsize\color{awSlate} Central, peripheral \& opt.\ quadrants}
  };

  \draw[draw=awNavy!65, fill=white, rounded corners=2pt, line width=0.6pt] (12.86,-6.48) rectangle (16.92,-5.24);
  \node[align=center, inner sep=0pt] at (14.89,-5.86) {
    \textbf{12 Feature Families}\\[2pt]
    {\scriptsize\color{awSlate} Density, calibre, tortuosity, \dots}
  };

  \draw[arr] (10.45,-3.72) -- node[pos=0.45, right=3pt, font=\sffamily\scriptsize\color{awSlate}]{masks \& disc landmarks} (10.45,-4.40);
  \draw[arr] (8.04,-5.86) -- (8.42,-5.86);
  \draw[arr] (12.48,-5.86) -- (12.86,-5.86);
  \draw[darr] (1.525,-3.32) |- (3.70,-5.58);

  \draw[draw=awNavy!80, fill=awGreenSoft, rounded corners=2pt, line width=0.7pt] (3.70,-8.64) rectangle (10.15,-7.44);
  \node[align=center, inner sep=0pt] at (6.925,-8.04) {
    \textbf{Vascular Measurements}\\[2pt]
    {\scriptsize\color{awSlate} Status-flagged biomarker table}
  };

  \draw[draw=awNavy!80, fill=awGreenSoft, rounded corners=2pt, line width=0.7pt] (10.75,-8.64) rectangle (17.20,-7.44);
  \node[align=center, inner sep=0pt] at (13.975,-8.04) {
    \textbf{Segmentation Outputs}\\[2pt]
    {\scriptsize\color{awSlate} Vessel, optic-disc \& A/V masks}
  };

  \draw[arr] (6.925,-6.76) -- (6.925,-7.44);
  \draw[arr] (17.20,-2.82) -- (17.64,-2.82) -- (17.64,-7.10) -- (13.975,-7.10) -- (13.975,-7.44);
  \node[font=\sffamily\scriptsize\color{awSlate}, rotate=-90, anchor=south] at (17.68,-4.96) {direct mask export};

  \end{tikzpicture}%
  }
  \caption{Overview of the AutoMorph-Wide workflow. Quality grading filters out ungradable captures prior to anatomical segmentation, and segmentation (Stage~2) is decoupled from quantitative vascular measurement (Stage~3).}
  \label{fig:pipeline}
\end{figure}
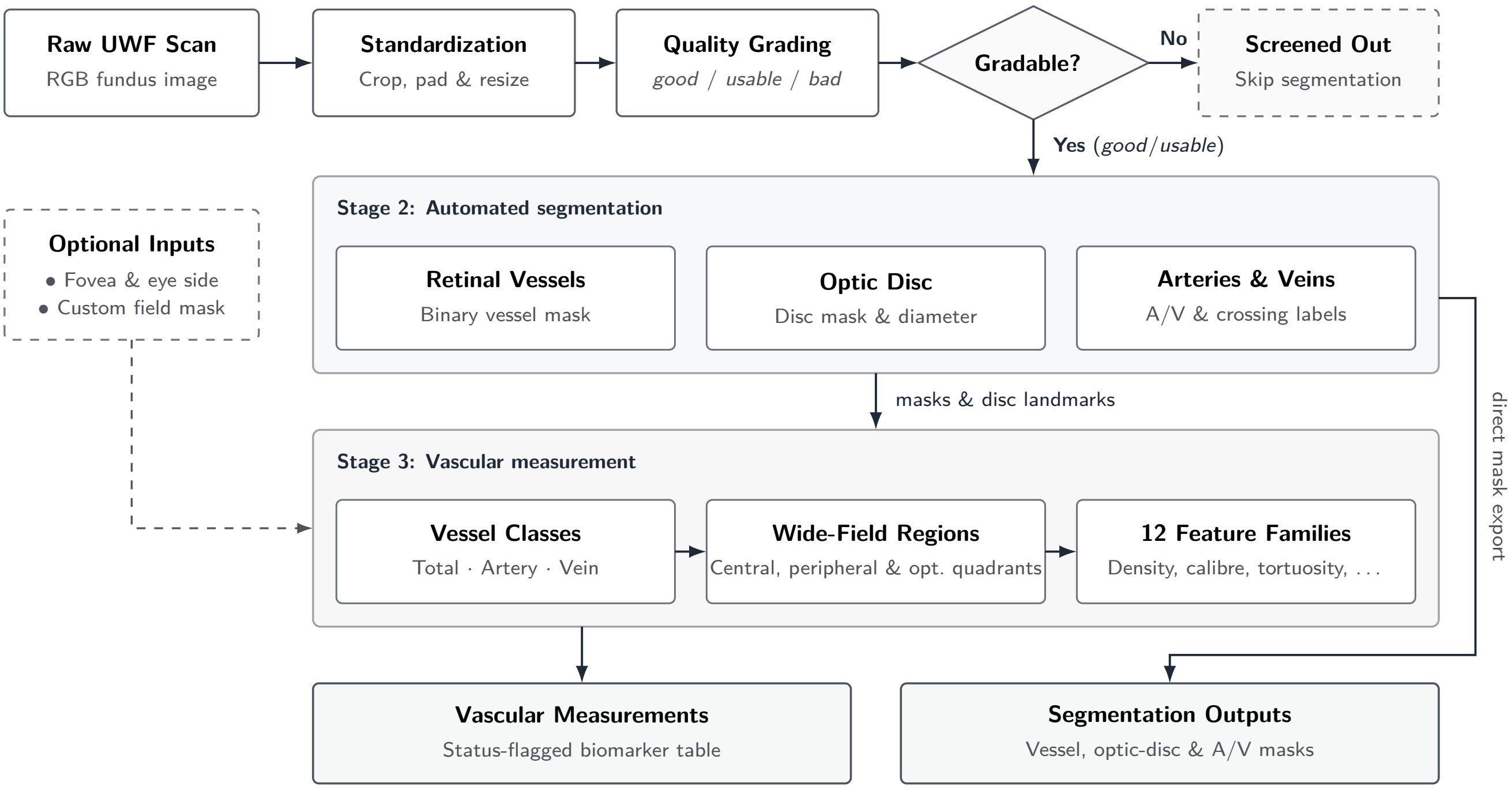

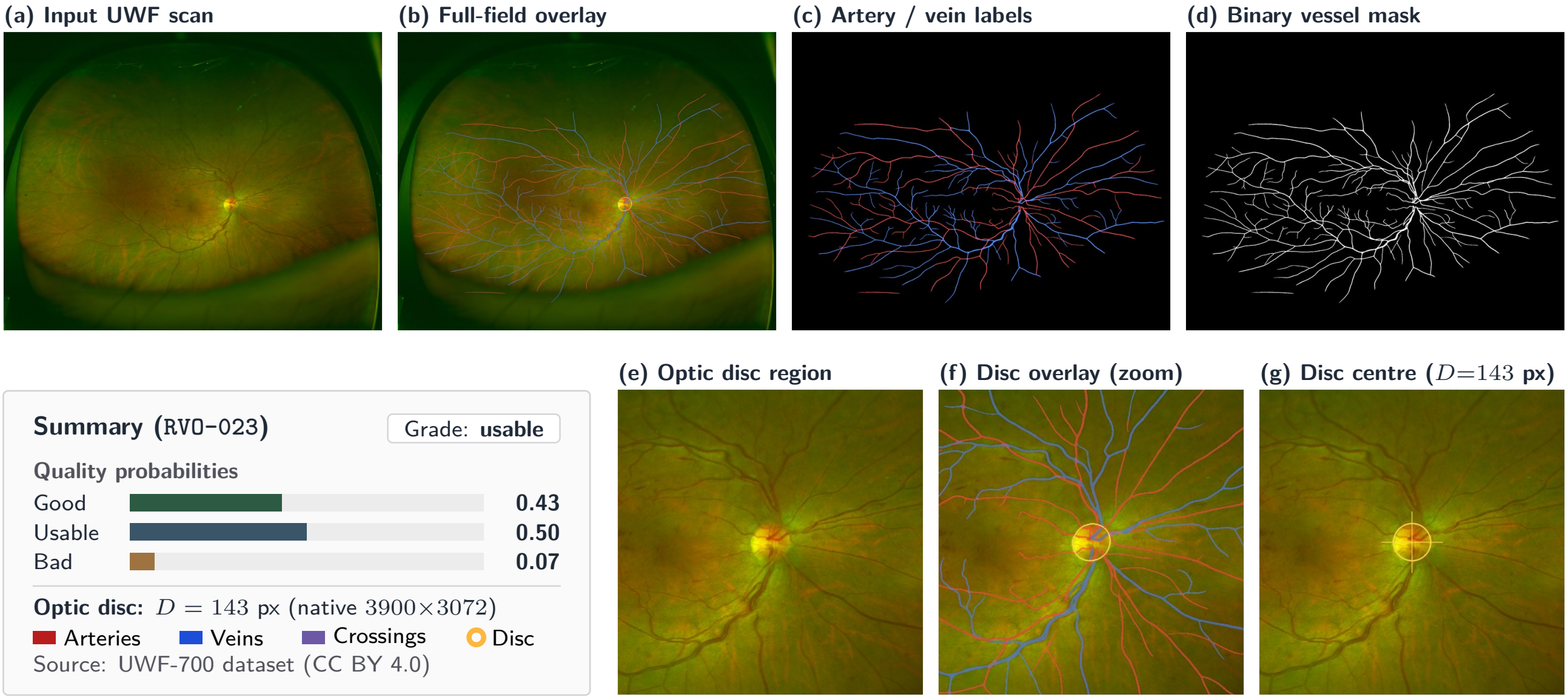
\begin{figure}[htbp]
  \centering
  \begin{tikzpicture}[font=\sffamily\scriptsize]
    \def\fw{4.12}
    \node[anchor=base west, inner sep=0pt, font=\sffamily\scriptsize\bfseries\color{awNavy}] at (0.00, 3.36) {(a) Input UWF scan};
    \node[anchor=south west, inner sep=0pt, draw=awBorder, line width=0.4pt] at (0.00, 0) {\includegraphics[width=\fw cm]{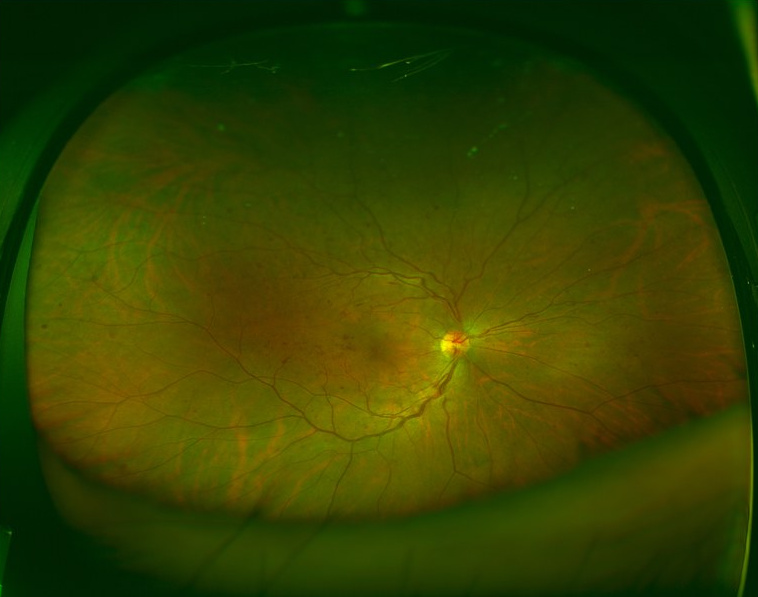}};
    \node[anchor=base west, inner sep=0pt, font=\sffamily\scriptsize\bfseries\color{awNavy}] at (4.30, 3.36) {(b) Full-field overlay};
    \node[anchor=south west, inner sep=0pt, draw=awBorder, line width=0.4pt] at (4.30, 0) {\includegraphics[width=\fw cm]{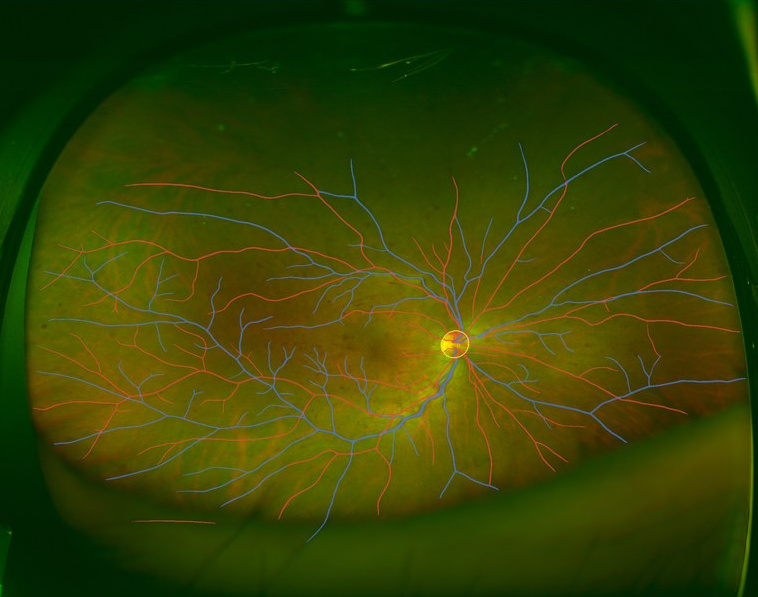}};
    \node[anchor=base west, inner sep=0pt, font=\sffamily\scriptsize\bfseries\color{awNavy}] at (8.60, 3.36) {(c) Artery / vein labels};
    \node[anchor=south west, inner sep=0pt, draw=awBorder, line width=0.4pt] at (8.60, 0) {\includegraphics[width=\fw cm]{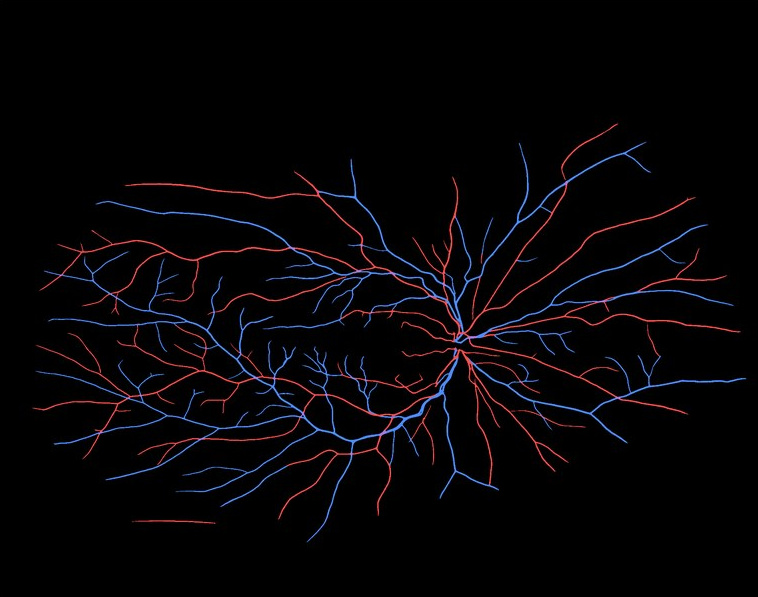}};
    \node[anchor=base west, inner sep=0pt, font=\sffamily\scriptsize\bfseries\color{awNavy}] at (12.90, 3.36) {(d) Binary vessel mask};
    \node[anchor=south west, inner sep=0pt, draw=awBorder, line width=0.4pt] at (12.90, 0) {\includegraphics[width=\fw cm]{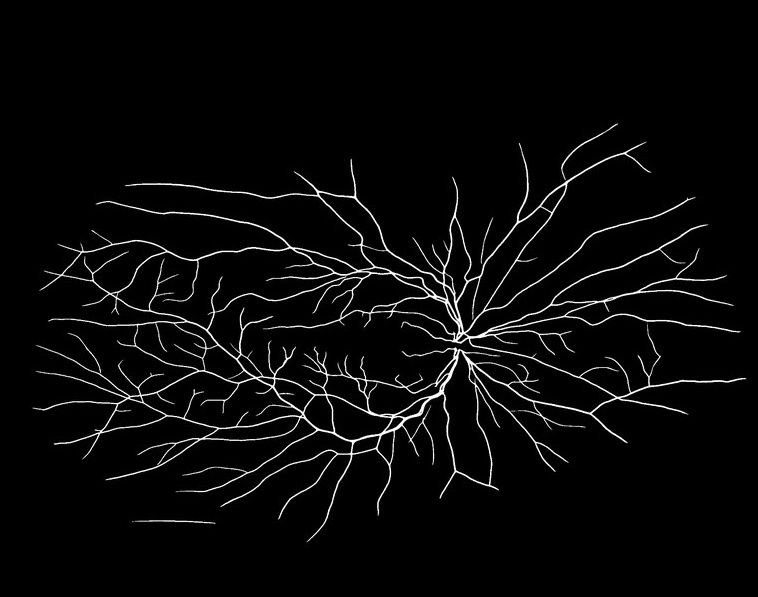}};

    \begin{scope}[yshift=-3.98cm]
      \def\dh{3.32}
      \draw[draw=awBorder, fill=awSlateLight, rounded corners=1.5pt, line width=0.5pt]
        (0, 0) rectangle (6.40, \dh);

      \node[anchor=west, inner sep=0pt, font=\sffamily\footnotesize\bfseries\color{awNavy}] at (0.32, 2.91) {Summary (\tcode{RVO-023})};
      \node[anchor=east, font=\sffamily\scriptsize\color{awNavy}, draw=awBorder, fill=white, rounded corners=1.5pt, inner xsep=5pt, inner ysep=2.0pt, line width=0.45pt]
        at (6.08, 2.91) {Grade: \textbf{usable}};

      \node[anchor=west, inner sep=0pt, font=\sffamily\scriptsize\color{awSlate}] at (0.32, 2.43) {\textbf{Quality probabilities}};
      \foreach \by/\blbl/\bval/\bcol in {
        2.10/{Good}/0.43/awGreen,
        1.78/{Usable}/0.50/awTeal,
        1.46/{Bad}/0.07/awAmberLine%
      }{
        \node[anchor=west, inner sep=0pt, font=\sffamily\scriptsize\color{awNavy}] at (0.32, \by) {\blbl};
        \fill[awBorder!45] (1.38, {\by - 0.095}) rectangle (5.24, {\by + 0.095});
        \fill[\bcol] (1.38, {\by - 0.095}) rectangle ({1.38 + \bval*3.86}, {\by + 0.095});
        \node[anchor=east, inner sep=0pt, font=\sffamily\scriptsize\bfseries\color{awNavy}] at (6.08, \by) {\bval};
      }

      \draw[awBorder, line width=0.45pt] (0.32, 1.19) -- (6.08, 1.19);
      \node[anchor=west, inner sep=0pt, font=\sffamily\scriptsize\color{awNavy}] at (0.32, 0.94) {\textbf{Optic disc:} $D = 143$~px (native $3900{\times}3072$)};

      \fill[awArtery] (0.32, 0.56) rectangle (0.57, 0.70);
      \node[anchor=west, inner sep=0pt, font=\sffamily\scriptsize] at (0.65, 0.63) {Arteries};
      \fill[awVein] (1.92, 0.56) rectangle (2.17, 0.70);
      \node[anchor=west, inner sep=0pt, font=\sffamily\scriptsize] at (2.25, 0.63) {Veins};
      \fill[Violet!85] (3.26, 0.56) rectangle (3.51, 0.70);
      \node[anchor=west, inner sep=0pt, font=\sffamily\scriptsize] at (3.59, 0.63) {Crossings};
      \draw[Dandelion!90!orange, line width=1.6pt] (5.16, 0.63) circle (0.08);
      \node[anchor=west, inner sep=0pt, font=\sffamily\scriptsize] at (5.32, 0.63) {Disc};

      \node[anchor=west, inner sep=0pt, font=\sffamily\scriptsize\color{awSlate}] at (0.32, 0.32) {Source: UWF-700 dataset (CC~BY~4.0)};

      \node[anchor=base west, inner sep=0pt, font=\sffamily\scriptsize\bfseries\color{awNavy}] at (6.70, 3.44) {(e) Optic disc region};
      \node[anchor=south west, inner sep=0pt, draw=awBorder, line width=0.4pt] at (6.70, 0) {\includegraphics[width=\dh cm, height=\dh cm]{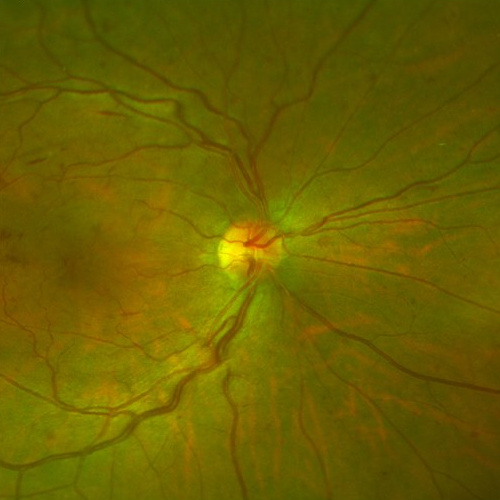}};
      \node[anchor=base west, inner sep=0pt, font=\sffamily\scriptsize\bfseries\color{awNavy}] at (10.20, 3.44) {(f) Disc overlay (zoom)};
      \node[anchor=south west, inner sep=0pt, draw=awBorder, line width=0.4pt] at (10.20, 0) {\includegraphics[width=\dh cm, height=\dh cm]{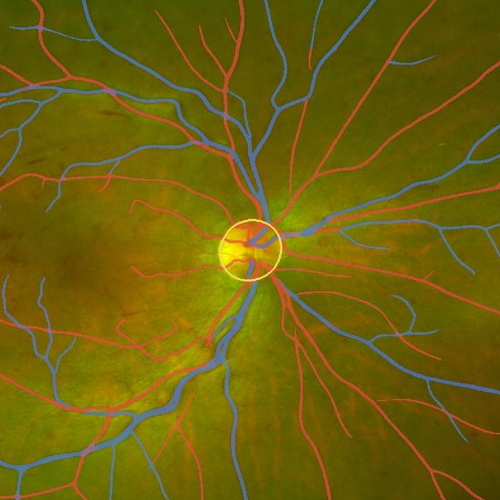}};
      \node[anchor=base west, inner sep=0pt, font=\sffamily\scriptsize\bfseries\color{awNavy}] at (13.70, 3.44) {(g) Disc centre ($D{=}143$~px)};
      \node[anchor=south west, inner sep=0pt, draw=awBorder, line width=0.4pt] at (13.70, 0) {\includegraphics[width=\dh cm, height=\dh cm]{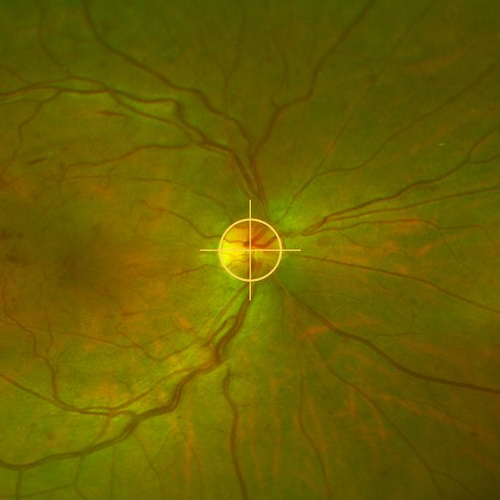}};
    \end{scope}
  \end{tikzpicture}
  \caption{Representative AutoMorph-Wide output on a public UWF photograph (\tcode{RVO-023}, UWF-700~\citep{he2024uwf700,he2024uwf700data}, CC~BY~4.0; native $3900{\times}3072$~px). \textbf{(a--d)}~Input scan, overlay, A/V map, and binary vessel mask (minor isolated eyelid-edge false positive at lower left). \textbf{(e--g)}~Magnified optic disc showing A/V separation, predicted disc circle/centroid, and native-grid diameter ($D{=}143$~px), with quality probabilities on the left.}
  \label{fig:example}
\end{figure}

AutoMorph-Wide processes raw UWF fundus photographs through automated image standardization, quality grading, anatomical segmentation, and quantitative vascular measurement to produce high-resolution segmentation masks and structured vascular measurements (Figure~\ref{fig:pipeline}). Anatomical segmentation (Stage~2) is decoupled from vascular measurement (Stage~3), allowing existing or externally curated masks to be audited or re-measured directly without repeating segmentation. Table~\ref{tab:modules} summarizes the four modules used for quality grading and segmentation, and Figure~\ref{fig:example} shows a representative qualitative output on a public UWF photograph.

\begin{itemize}[leftmargin=1.4em, itemsep=2.5pt, topsep=3pt]
  \item \textbf{Standardized input geometry:} ingests standard RGB images (JPEG, TIFF, PNG) across diverse native resolutions (e.g.\ $2600\times 2048$ to $4000\times 4000$~pixels), crops outer black camera borders, pads to a centred square without stretching, and resizes every scan to a standardized $2560\times 2560$ working grid while maintaining an exact reversible coordinate mapping back to the original image.
  \item \textbf{Automated quality gating:} automatically scores every capture as \emph{good}, \emph{usable}, or \emph{bad} prior to segmentation. Ungradable (\emph{bad}) images are bypassed automatically (with predicted class probabilities retained), preventing degraded scans from contaminating downstream analyses.
  \item \textbf{Topology-consistent artery/vein separation:} is designed to maintain coherent artery and vein identities along long vascular branches while explicitly assigning ambiguous arteriovenous crossings to a third crossing/uncertain class instead of forcing arbitrary mid-branch swaps.
\end{itemize}

\begin{table}[htbp]
  \centering
  \caption{Core modules in AutoMorph-Wide (operating at $2560\times 2560$ working resolution).}
  \label{tab:modules}
  \footnotesize
  \renewcommand{\arraystretch}{1.24}
  \begin{tabularx}{\linewidth}{@{}L{2.45cm}L{3.95cm}Y@{}}
    \toprule
    \textbf{Module} & \textbf{Primary Role} & \textbf{Key Output Produced} \\
    \midrule
    Image quality & Automated scan screening & Class grade (\emph{good}, \emph{usable}, or \emph{bad}) plus class probabilities. \\
    \rowsep
    Retinal vessels & Full-field vascular delineation & High-resolution binary mask of central and peripheral retinal vasculature. \\
    \rowsep
    Optic disc & Anatomical landmark detection & Optic-disc mask, centroid coordinates, and equivalent-circle diameter $D = 2\sqrt{A/\pi}$ (area $A$). \\
    \rowsep
    Artery / vein & Vessel-type separation & Topology-consistent artery, vein, and crossing/uncertain label map. \\
    \bottomrule
  \end{tabularx}
\end{table}

\FloatBarrier
\section{Observation Windows and Quantified Biomarkers}
\label{sec:biomarkers}

To support both posterior-pole phenotyping and wide-field vascular analysis, AutoMorph-Wide measures three overlapping vessel classes (analysed separately): total vasculature (from the binary vessel mask), arteries, and veins. Ambiguous crossing/uncertain pixels at intersections are retained inside both artery and vein masks so individual vessels remain continuous; because these pixels overlap, artery and vein areas or counts should not be summed to reconstruct total vasculature.

\subsection{Standardized Wide-Field Observation Windows}

\begin{figure}[htbp]
  \centering
  \resizebox{0.94\linewidth}{!}{%
  \begin{tikzpicture}
    \begin{scope}[xshift=0cm, scale=0.39]
      \fill[awSlateLight] (-10.8,-9.5) rectangle (10.8,9.5);
      \draw[awNavy, thick, dashed] (-10.8,-9.5) rectangle (10.8,9.5);

      \begin{scope}
        \clip (-10.8,-9.5) rectangle (10.8,9.5);
        \coordinate (OD) at (1.6,0);
        \coordinate (FOV) at (-1.4,-0.34);

        \fill[awSlate!10] (OD) circle (10.0);
        \fill[awTealSoft!65] (OD) circle (7.5);
        \fill[awTealSoft!95] (OD) circle (5.0);
        \fill[awVeinSoft] (OD) circle (2.5);
        \fill[awArterySoft] (OD) circle (1.5);
        \fill[awAmberSoft] (OD) circle (1.0);
        \fill[awAmberLine!75] (OD) circle (0.5);

        \filldraw[fill=awAmberLine, fill opacity=0.28, draw=awAmber, draw opacity=1, line width=0.95pt]
          ($(OD)+(-83.5:3.25)$) -- ($(OD)+(-83.5:4.25)$)
          arc[start angle=-83.5, end angle=96.5, radius=4.25]
          -- ($(OD)+(96.5:3.25)$)
          arc[start angle=96.5, end angle=-83.5, radius=3.25] -- cycle;

        \draw[awSlate!70, line width=0.65pt] (OD) circle (10.0);
        \draw[awTeal!75, line width=0.7pt] (OD) circle (7.5);
        \draw[awTeal, line width=0.85pt] (OD) circle (5.0);
        \draw[awVein, line width=0.9pt] (OD) circle (2.5);
        \draw[awArtery, line width=0.9pt] (OD) circle (1.5);
        \draw[awAmber, line width=0.8pt] (OD) circle (1.0);
        \draw[awNavy, line width=0.85pt] (OD) circle (0.5);

        \draw[awSlate!75, dashed, line width=0.65pt] ($(OD)+(231.5:14)$) -- ($(OD)+(51.5:14)$);
        \draw[awSlate!75, dashed, line width=0.65pt] ($(OD)+(141.5:14)$) -- ($(OD)+(-38.5:14)$);
      \end{scope}

      \fill[awNavy] (OD) circle (0.22);
      \fill[awNavy] (FOV) circle (0.24);
      \draw[-{Latex[length=2.0mm]}, awNavy, line width=0.9pt] (OD) -- ($(OD)+(186.5:7.25)$);
      \node[below=1.5pt, font=\sffamily\scriptsize\bfseries\color{awNavy}, fill=white, fill opacity=0.85, text opacity=1, inner sep=1pt] at (-6.0,-1.05) {Temporal axis};
      \draw[-{Latex[length=2.0mm]}, awNavy, line width=0.9pt] (OD) -- ($(OD)+(96.5:4.9)$);
      \node[below right=0.5pt, font=\sffamily\scriptsize\bfseries\color{awNavy}, fill=white, fill opacity=0.85, text opacity=1, inner sep=1pt] at (1.30,4.65) {Sup.\ axis};
      \node[above=2pt, font=\sffamily\scriptsize\color{awNavy}, fill=white, fill opacity=0.75, text opacity=1, inner sep=0.6pt] at (-1.65,-0.08) {Fovea};

      \node[font=\sffamily\scriptsize\bfseries\color{awArtery}] at (1.6,-1.25) {B};
      \node[font=\sffamily\scriptsize\bfseries\color{awVein}] at (1.6,-2.05) {$C_{\text{out}}$};
      \node[font=\sffamily\scriptsize\bfseries\color{awTeal}] at (-1.85,2.95) {$P_1$};
      \node[font=\sffamily\scriptsize\bfseries\color{awTeal}] at (-3.55,4.85) {$P_2$};
      \node[font=\sffamily\scriptsize\bfseries\color{awSlate}] at (-5.3,6.45) {$P_3$};
      \node[font=\sffamily\scriptsize\bfseries\color{awAmber}, rotate=-83.5] at ($(OD)+(6.5:3.75)$) {Nasal};

      \node[font=\sffamily\scriptsize\bfseries\color{awSlate}, fill=white, fill opacity=0.85, text opacity=1, inner sep=1.4pt] at (1.05,6.95) {SUPERIOR};
      \node[font=\sffamily\scriptsize\bfseries\color{awSlate}, fill=white, fill opacity=0.85, text opacity=1, inner sep=1.4pt] at (2.25,-8.05) {INFERIOR};
      \node[font=\sffamily\scriptsize\bfseries\color{awSlate}, fill=white, fill opacity=0.85, text opacity=1, inner sep=1.4pt] at (-8.05,1.15) {TEMPORAL};
      \node[font=\sffamily\scriptsize\bfseries\color{awSlate}, fill=white, fill opacity=0.85, text opacity=1, inner sep=1.4pt] at (8.30,0.75) {NASAL};

      \node[anchor=north west, font=\sffamily\scriptsize\bfseries\color{awNavy}, fill=white, fill opacity=0.92, text opacity=1, rounded corners=1.2pt, inner sep=2.2pt] at (-10.35,9.05) {W: full image ($2560^2$, schematic)};
      \draw[decorate, decoration={brace, amplitude=2.8pt, mirror}, awNavy, line width=0.75pt] (-0.9,-2.78) -- (4.1,-2.78) node[midway, below=2.5pt, font=\sffamily\scriptsize, fill=white, fill opacity=0.88, text opacity=1, inner sep=1.2pt]{$C = B \cup C_{\text{out}}$};
    \end{scope}

    \begin{scope}[xshift=4.85cm, yshift=0cm]
      \draw[awBorder, fill=white, rounded corners=1.5pt, line width=0.5pt] (0,-3.705) rectangle (7.80,3.705);
      \node[anchor=north, font=\sffamily\footnotesize\bfseries\color{awNavy}] at (3.90,3.38) {How Vessels Are Assigned to Regions};

      \begin{scope}[yshift=1.62cm]
        \fill[awTealSoft] (2.0,-0.78) rectangle (5.8,0.78);
        \draw[awTeal, dashed, line width=0.75pt] (2.0,-0.78) rectangle (5.8,0.78);
        \node[anchor=north east, font=\sffamily\scriptsize\bfseries\color{awTeal}] at (5.70,0.72) {Region $Z$};
        \draw[awSlate!45, line width=2.2pt] (0.6,-0.18) .. controls (1.2,0.0) .. (2.0,0.14);
        \draw[awSlate!45, line width=2.2pt] (5.8,0.14) .. controls (6.5,0.04) .. (7.2,-0.22);
        \draw[awArtery, line width=2.6pt] (2.0,0.14) .. controls (3.2,0.38) and (4.5,-0.14) .. (5.8,0.14);
        \foreach \x/\y in {2.5/0.22, 3.1/0.27, 3.7/0.14, 4.3/0.02, 4.9/0.05, 5.45/0.11}{
          \draw[awNavy, line width=0.7pt] (\x,\y-0.23) -- (\x,\y+0.23);
        }
        \node[anchor=west, font=\sffamily\scriptsize\bfseries\color{awNavy}] at (0.48,-1.10) {(a) In-region portion (\emph{chop})};
        \node[anchor=west, font=\sffamily\scriptsize\color{awSlate}] at (0.48,-1.42) {Measures only vessel pixels \& widths inside $Z$};
        \node[anchor=west, font=\sffamily\scriptsize\color{awSlate}] at (0.48,-1.72) {Used for: density, calibre, fractal dim.\ \& ratios};
      \end{scope}

      \draw[awBorder, line width=0.55pt] (0.48,-0.46) -- (7.32,-0.46);

      \begin{scope}[yshift=-1.58cm]
        \fill[awTealSoft] (2.0,-0.68) rectangle (5.8,0.68);
        \draw[awTeal, dashed, line width=0.75pt] (2.0,-0.68) rectangle (5.8,0.68);
        \node[anchor=north east, font=\sffamily\scriptsize\bfseries\color{awTeal}] at (5.70,0.62) {Region $Z$};
        \draw[awVein, line width=2.5pt] (0.65,-0.28) .. controls (2.8,0.20) and (4.8,-0.14) .. (7.05,0.18);
        \draw[awNavy, dotted, line width=0.8pt] (0.65,-0.28) -- (7.05,0.18);
        \fill[awNavy] (0.65,-0.28) circle (0.075) (7.05,0.18) circle (0.075);
        \fill[awArtery] (3.85,0.03) circle (0.095);
        \node[below=3.5pt, font=\sffamily\scriptsize\bfseries\color{awArtery}] at (3.85,-0.02) {midpoint inside $Z$};
        \node[anchor=west, font=\sffamily\scriptsize\bfseries\color{awNavy}] at (0.48,-1.00) {(b) Uncut segment (\emph{whole})};
        \node[anchor=west, font=\sffamily\scriptsize\color{awSlate}] at (0.48,-1.32) {Keeps full segment intact, assigned by midpoint};
        \node[anchor=west, font=\sffamily\scriptsize\color{awSlate}] at (0.48,-1.62) {Used for: tortuosity, curvature, width gradients};
      \end{scope}
    \end{scope}
  \end{tikzpicture}%
  }
  \caption{\textbf{Left:} Schematic (not to scale) of optic-disc-scaled observation windows for a right eye (OD) inside the $2560\times 2560$ canvas ($W$). Radii are multiples of disc diameter ($D$) from the disc centre; for left eyes (OS), orientation is mirrored per the supplied OD/OS label. \textbf{Right:} Spatial aggregation distinguishes \emph{in-region} clipping (\emph{chop}, e.g.\ density and calibre) from \emph{uncut segments} (\emph{whole}, assigned by midpoint for tortuosity and curvature).}
  \label{fig:zones}
\end{figure}
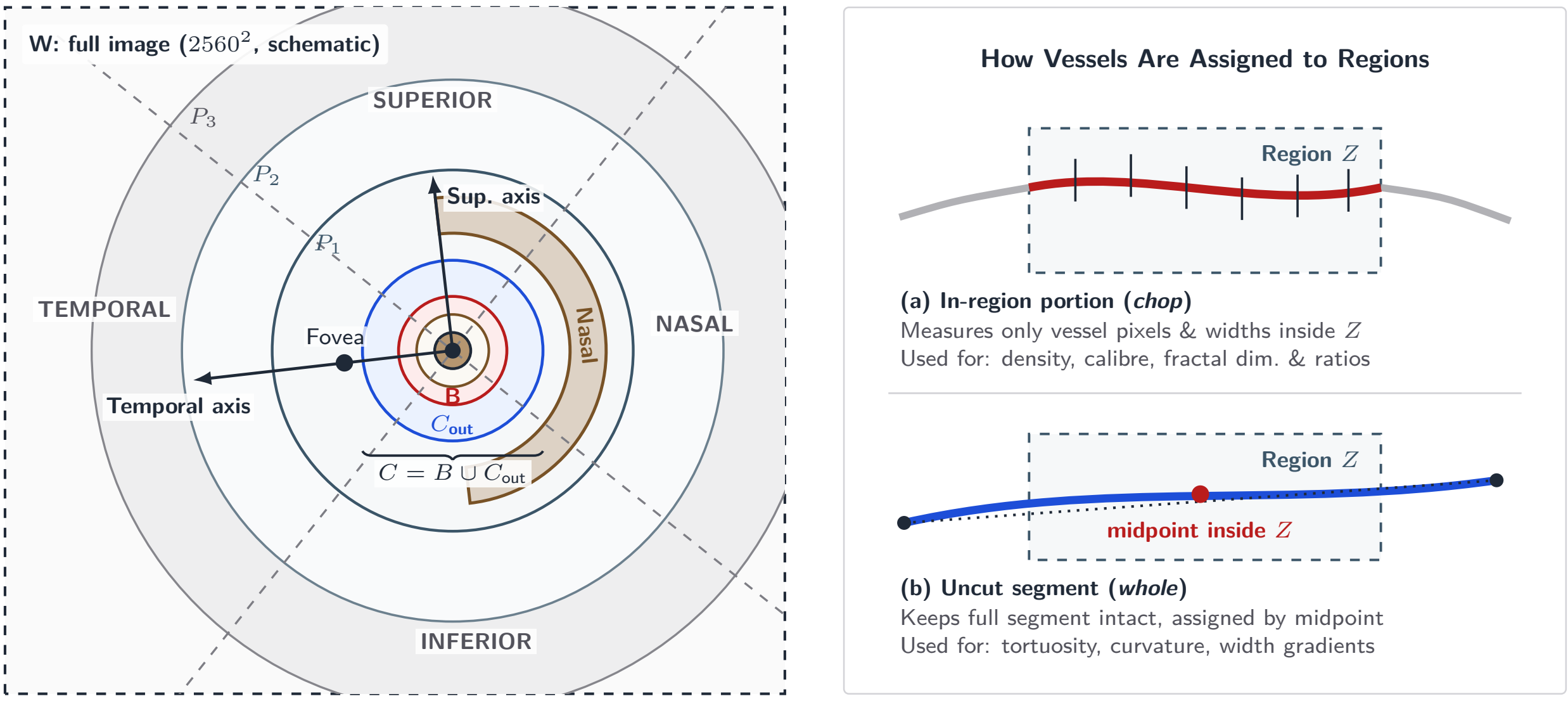

Regions are anchored to the detected optic-disc centre (all radii measured from the disc centre) and scaled by each image's equivalent-circle optic-disc diameter ($D$), normalizing window extent across eyes (Figure~\ref{fig:zones} and Table~\ref{tab:zones}); \tcode{P1}--\tcode{P3} are computational distance bands rather than strict anatomical boundaries (the macula typically falls within \tcode{P1}). When optional fovea coordinates and eye laterality (OD/OS; right/left eye) are supplied, each concentric ring can be further partitioned into four $90^\circ$ quadrants (\emph{temporal}, \emph{nasal}, \emph{superior}, \emph{inferior}), and a separate nasal peripheral half-annulus ($3.25$--$4.25\,D$) is enabled. Without these orientation inputs, quadrant and nasal-annulus regions are omitted rather than inferred from image borders or filenames.

\FloatBarrier
\begin{table}[htbp]
  \centering
  \caption{Wide-field and central observation windows supported by AutoMorph-Wide (radii from optic-disc centre).}
  \label{tab:zones}
  \footnotesize
  \renewcommand{\arraystretch}{1.08}
  \newcommand{\zsep}{\arrayrulecolor{awBorder}\specialrule{0.32pt}{2.1pt}{2.1pt}\arrayrulecolor{black}}
  \begin{tabularx}{\linewidth}{@{}L{2.05cm}L{2.45cm}L{3.55cm}Y@{}}
    \toprule
    \textbf{Window} & \textbf{Radial Extent} & \textbf{Inputs Needed} & \textbf{Analytical Role} \\
    \midrule
    \tcode{W} (Full) & Entire $2560^2$ image & Image / mask only & Global full-image index (available if disc is undetected). \\
    \zsep
    \tcode{B} & $1.0$--$1.5\,D$ & Detected disc & Standard posterior-pole ring for central calibre equivalents. \\
    \zsep
    \tcode{C} & $1.0$--$2.5\,D$ & Detected disc & Extended central ring ($B \cup C_{\text{out}}$) mirroring CFP conventions. \\
    \zsep
    $C_{\text{out}}$ & $1.5$--$2.5\,D$ & Detected disc & Non-overlapping central baseline for peripheral-to-central ratios. \\
    \zsep
    \tcode{P1} & $2.5$--$5.0\,D$ & Detected disc & Inner mid-peripheral distance band (contains macula). \\
    \zsep
    \tcode{P2} & $5.0$--$7.5\,D$ & Detected disc & Outer mid-peripheral distance band. \\
    \zsep
    \tcode{P3} & $7.5$--$10.0\,D$ & Detected disc & Far-peripheral distance band (records in-grid coverage). \\
    \midrule
    Nasal annulus & $3.25$--$4.25\,D$ (nasal) & Detected disc + fovea, OD/OS\textsuperscript{*} & Optional nasal half-annulus for peripheral nasal calibre~\citep{robertson2020uwf}. \\
    \zsep
    Quadrants & Four $90^\circ$ sectors & Detected disc + fovea, OD/OS\textsuperscript{*} & Optional temporal, nasal, superior, and inferior ring partitions. \\
    \bottomrule
  \end{tabularx}
  \vspace{1.5pt}\par
  {\raggedright\scriptsize \textsuperscript{*}Fovea coordinates and eye laterality (OD/OS) are optional user-supplied inputs; all other regions require no external orientation.\par}
\end{table}

\FloatBarrier
\subsection{Twelve Vascular Feature Families}

AutoMorph-Wide computes 7 core feature families enabled by default (\tcode{C01}--\tcode{C07}) and 5 optional secondary families (\tcode{S01}--\tcode{S05}), summarized in Table~\ref{tab:features}. Central vessel area density (\tcode{C02}), average width, Knudtson~\citep{knudtson2003revised} and Hubbard~\citep{hubbard1999methods} calibre summaries, and binary box-counting fractal dimension follow original AutoMorph definitions~\citep{zhou2022automorph} to maintain definitional consistency with prior CFP literature. By default, regional density denominators use each zone's in-grid pixel area outside the optic disc (\tcode{W} uses the full standardized canvas); widths are reported in units of $D$ when the disc is detected (pixels otherwise, or physical mm/$\mu$m when pixel-scale calibration is supplied), length density and curvature in $D^{-1}$ ($\text{px}^{-1}$ or $\text{mm}^{-1}$ accordingly), and area density and tortuosity are dimensionless.

Every reported measurement carries one of three explicit status flags (distinct from the image quality grades): \emph{valid} (standard criteria met), \emph{provisional} (computed successfully, but warranting caution, such as calibre summaries drawn from junction-split segments or exploratory peripheral width gradients in \tcode{S02}), or \emph{unavailable} (recorded as empty rather than zero when a landmark or minimum vessel sample requirement is unmet).

\begin{table}[htbp]
  \centering
  \caption{Summary of the 12 vascular feature families extracted by AutoMorph-Wide (T: total, A: artery, V: vein, AVR: arteriole-to-venule ratio).}
  \label{tab:features}
  \footnotesize
  \renewcommand{\arraystretch}{1.06}
  \renewcommand{\rowseptight}{\arrayrulecolor{awBorder}\specialrule{0.32pt}{1.95pt}{1.95pt}\arrayrulecolor{black}}
  \begin{tabularx}{\linewidth}{@{}L{0.75cm}L{2.78cm}L{1.68cm}L{1.25cm}Y@{}}
    \toprule
    \textbf{ID} & \textbf{Feature Family} & \textbf{Classes} & \textbf{Group} & \textbf{What It Quantifies} \\
    \midrule
    \tcode{C01} & Coverage \& QC & T, A, V & Core & In-grid fraction of each theoretical zone (coverage), eligible segment counts, width-sample counts, and retained vessel length for dataset auditing. \\
    \rowseptight
    \tcode{C02} & Vessel area density & T, A, V & Core & Fraction of the in-grid observation window occupied by segmented vessels. \\
    \rowseptight
    \tcode{C03} & Vessel length density & T, A, V & Core & Total un-split vascular centreline length (before junction cutting) divided by in-grid region area. \\
    \rowseptight
    \tcode{C04} & Vessel width & T, A, V & Core & Overall average vessel width plus cross-sectional width distribution (\emph{p10}, median, \emph{p90}, and interquartile range). \\
    \rowseptight
    \tcode{C05} & Distance tortuosity & T, A, V & Core & Median arc-to-chord length ratio of intact segments, reported overall and stratified by segment length (\emph{short}, \emph{medium}, \emph{long}). \\
    \rowseptight
    \tcode{C06} & Central calibre & A, V, AVR & Core & Central retinal arteriolar and venular equivalents (CRAE, CRVE) and AVR via Knudtson~\citep{knudtson2003revised} and Hubbard~\citep{hubbard1999methods} summaries in zones $B$ and $C$. \\
    \rowseptight
    \tcode{C07} & Spatial profiles & T, A, V & Core & Peripheral-to-central ratios ($P_1$--$P_3$ relative to $C_{\text{out}}$) and optional directional quadrant contrasts (superior--inferior, nasal--temporal) for density (\tcode{C02}, \tcode{C03}) and median width (\tcode{C04}). \\
    \midrule
    \tcode{S01} & Nasal calibre & A, V, AVR & Optional & Mean width of the top-3 widest arteries and veins in the optional nasal annulus and corresponding nasal AVR~\citep{robertson2020uwf}. \\
    \rowseptight
    \tcode{S02} & Width gradients & T, A, V & Optional & Exploratory per-segment vessel tapering rate along vessel length and moving outward from the optic disc~\citep{joseph2024uwf}. \\
    \rowseptight
    \tcode{S03} & Fractal dimension & T, A, V & Optional & Vascular branching complexity via box-counting fractal dimension and linear goodness-of-fit ($R^2$). \\
    \rowseptight
    \tcode{S04} & Curvature & T, A, V & Optional & Mean absolute path curvature and excess-length density across length strata, complementing arc-to-chord tortuosity. \\
    \rowseptight
    \tcode{S05} & Local junctions & T, A, V & Optional & Counts of three-arm vascular junctions and median minimum branching angle inside each region. \\
    \bottomrule
  \end{tabularx}
\end{table}

\FloatBarrier
\section{Performance and Empirical Evaluation}
\label{sec:results}

All results below reflect AutoMorph-Wide's standard operating setting with no task-specific test-time tuning.

\subsection{Internal Cross-Validation, Reproducibility, and Formula Consistency}

In internal five-fold out-of-fold cross-validation on multi-source, expert-annotated Optos pseudocolour UWF scans (evaluated on the $2560\times 2560$ working grid), AutoMorph-Wide achieves a retinal vessel Dice of 0.865 ($n=40$ reference scans), an optic-disc Dice of 0.926 ($n=167$), and an optic-disc detection rate of 99.4\% ($n=167$). Run-to-run reproducibility against stored baseline outputs was verified across 100 unannotated UWF images per task and 16 raw multi-source images (Table~\ref{tab:repro}). On identical masks, AutoMorph-Wide matches original AutoMorph~\citep{zhou2022automorph} measurements with zero difference across 21 fractal-dimension tests and a maximum difference of $5.68\times 10^{-14}$ (floating-point rounding precision) across 12 central calibre tests.

\begin{table}[htbp]
  \centering
  \caption{Reproducibility of AutoMorph-Wide across independent runs against stored baseline outputs.}
  \label{tab:repro}
  \footnotesize
  \renewcommand{\arraystretch}{1.10}
  \begin{tabularx}{\linewidth}{@{}L{3.95cm}C{1.70cm}Y@{}}
    \toprule
    \textbf{Pipeline Step} & \textbf{Test Images} & \textbf{Observed Agreement} \\
    \midrule
    Image standardization & 16 & 100\% exact pixel match across JPEG and TIFF inputs (4 sources). \\
    \rowseptight
    Quality grading & 100 & 100/100 identical grades; all predicted probabilities matched to 6 decimal places. \\
    \rowseptight
    Optic-disc segmentation & 100 & 92/100 strictly identical masks; remaining 8 differed by at most 1~pixel per image. \\
    \rowseptight
    Retinal vessel segmentation & 100 & 99.996\% pixel agreement (512 of 13.3M vessel pixels differed; $\le 24$~px/image). \\
    \rowseptight
    A/V post-processing & 100 & 100/100 strictly identical label maps from identical probability inputs. \\
    \rowseptight
    End-to-end A/V labelling & 100 & 99.994\% pixel agreement (median 6~px/image; 60 total A$\leftrightarrow$V swaps across 13.3M px). \\
    \bottomrule
  \end{tabularx}
\end{table}

\FloatBarrier
\subsection{Cross-Device External Validation on Zeiss CLARUS}
\label{sec:external}

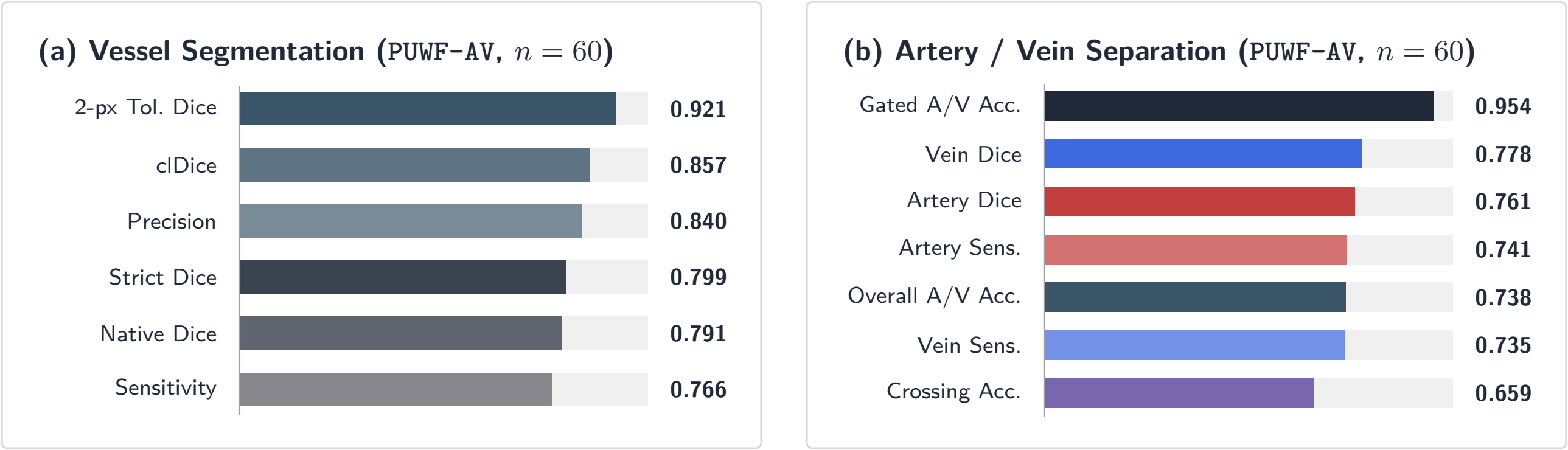
\begin{figure}[htbp]
  \centering
  \begin{tikzpicture}[font=\sffamily\footnotesize]
    \begin{scope}[xshift=0cm, yshift=0cm]
      \draw[awBorder, fill=white, rounded corners=1.5pt, line width=0.45pt] (0,0) rectangle (8.25,4.85);
      \node[anchor=base west, inner sep=0pt, font=\sffamily\small\bfseries\color{awNavy}] at (0.38, 4.22) {(a) Vessel Segmentation (\tcode{PUWF-AV}, $n=60$)};

      \foreach \y/\lbl/\val/\col in {
        3.56/{2-px Tol.\ Dice}/0.921/awTeal,
        2.95/{clDice}/0.857/awTeal!82,
        2.34/{Precision}/0.840/awTeal!68,
        1.73/{Strict Dice}/0.799/awNavy!88,
        1.12/{Native Dice}/0.791/awNavy!72,
        0.51/{Sensitivity}/0.766/awSlate!70%
      }{
        \node[anchor=east, font=\sffamily\scriptsize\color{awNavy}] at (2.46, \y+0.13) {\lbl};
        \fill[awBorder!35] (2.58, \y-0.05) rectangle (7.02, \y+0.31);
        \fill[\col] (2.58, \y-0.05) rectangle ({2.58 + \val*4.44}, \y+0.31);
        \node[anchor=west, font=\sffamily\scriptsize\bfseries\color{awNavy}] at (7.14, \y+0.13) {\val};
      }
      \draw[awSlate!55, line width=0.6pt] (2.58, 0.36) -- (2.58, 3.94);
    \end{scope}

    \begin{scope}[xshift=8.75cm, yshift=0cm]
      \draw[awBorder, fill=white, rounded corners=1.5pt, line width=0.45pt] (0,0) rectangle (8.25,4.85);
      \node[anchor=base west, inner sep=0pt, font=\sffamily\small\bfseries\color{awNavy}] at (0.38, 4.22) {(b) Artery / Vein Separation (\tcode{PUWF-AV}, $n=60$)};

      \foreach \y/\lbl/\val/\col in {
        3.60/{Gated A/V Acc.}/0.954/awNavy,
        3.08/{Vein Dice}/0.778/awVein!85,
        2.56/{Artery Dice}/0.761/awArtery!85,
        2.04/{Artery Sens.}/0.741/awArtery!62,
        1.52/{Overall A/V Acc.}/0.738/awTeal,
        1.00/{Vein Sens.}/0.735/awVein!62,
        0.48/{Crossing Acc.}/0.659/Violet!75%
      }{
        \node[anchor=east, font=\sffamily\scriptsize\color{awNavy}] at (2.46, \y+0.12) {\lbl};
        \fill[awBorder!35] (2.58, \y-0.04) rectangle (7.02, \y+0.28);
        \fill[\col] (2.58, \y-0.04) rectangle ({2.58 + \val*4.44}, \y+0.28);
        \node[anchor=west, font=\sffamily\scriptsize\bfseries\color{awNavy}] at (7.14, \y+0.12) {\val};
      }
      \draw[awSlate!55, line width=0.6pt] (2.58, 0.34) -- (2.58, 3.96);
    \end{scope}
  \end{tikzpicture}
  \caption{Cross-device external validation metrics on the 60 Zeiss CLARUS images of \tcode{PUWF-AV}~\citep{zhao2026puwfav} (Optos-trained model, tested out of the box). Bars show means across all 60 images; light grey tracks denote the $[0, 1]$ full scale (see Table~\ref{tab:puwf} for SDs and notes).}
  \label{fig:puwf_quant}
\end{figure}

\begin{figure}[htbp]
  \centering
  \resizebox{17.00cm}{!}{%
  \begin{tikzpicture}[font=\sffamily\scriptsize]
    \def\totw{15.88}
    \def\lw{3.50}
    \def\cw{2.79}
    \def\gap{0.30}
    \def\xA{3.82}
    \pgfmathsetmacro{\xB}{\xA + \cw + \gap}
    \pgfmathsetmacro{\xC}{\xB + \cw + \gap}
    \pgfmathsetmacro{\xD}{\xC + \cw + \gap}

    \node[anchor=base west, inner sep=0pt, font=\sffamily\footnotesize\bfseries\color{awNavy}] at (0, 0.48) {(a) Full-Field Vessel and Artery / Vein Segmentation (25th, Near-Median, and 75th Percentiles)};
    \node[anchor=base west, inner sep=0pt, font=\sffamily\scriptsize\bfseries\color{awSlate}] at (0.04, 0.12) {Percentile / Case};
    \node[anchor=base, inner sep=0pt, font=\sffamily\scriptsize\bfseries\color{awSlate}] at ({\xA + \cw/2}, 0.12) {Standardized Image};
    \node[anchor=base, inner sep=0pt, font=\sffamily\scriptsize\bfseries\color{awSlate}] at ({\xB + \cw/2}, 0.12) {Vessel Error Map};
    \node[anchor=base, inner sep=0pt, font=\sffamily\scriptsize\bfseries\color{awSlate}] at ({\xC + \cw/2}, 0.12) {Reference A/V};
    \node[anchor=base, inner sep=0pt, font=\sffamily\scriptsize\bfseries\color{awSlate}] at ({\xD + \cw/2}, 0.12) {Predicted A/V};
    \draw[awNavy, line width=0.8pt] (0, 0.00) -- (\totw, 0.00);

    \def\yOne{-2.89}
    \draw[draw=awBorder, fill=awSlateLight, rounded corners=2.5pt, line width=0.5pt] (0, \yOne) rectangle (\lw, {\yOne + \cw});
    \node[anchor=west, align=left, inner sep=0pt, text width=3.02cm, font=\sffamily\scriptsize] at (0.24, {\yOne + \cw/2}) {
      {\footnotesize\bfseries\color{awNavy} 25th Percentile}\\[0pt]
      {\color{awTeal}\textbf{Case \tcode{PU32}}}\\[1.5pt]
      Vessel Dice: 0.785\\
      2-px tol.\ Dice: 0.902\\
      clDice: 0.862\\[1.0pt]
      A/V Dice: 0.751 / 0.758\\
      Gated A/V: 95.1\%\\[1.0pt]
      Pred.\ disc $D$: 155.8~px
    };
    \node[anchor=south west, inner sep=0pt] at (\xA, \yOne) {\includegraphics[width=\cw cm, height=\cw cm]{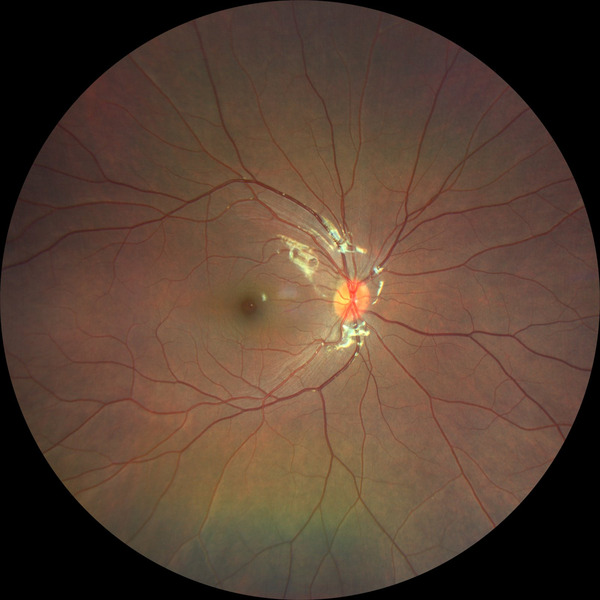}};
    \node[anchor=south west, inner sep=0pt] at (\xB, \yOne) {\includegraphics[width=\cw cm, height=\cw cm]{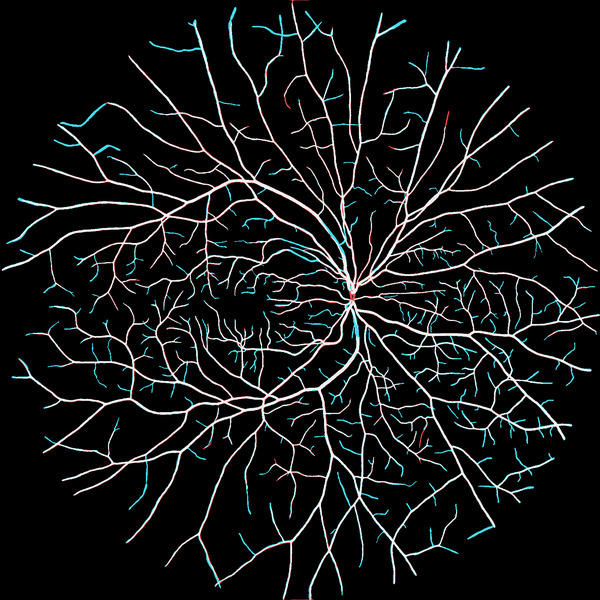}};
    \node[anchor=south west, inner sep=0pt] at (\xC, \yOne) {\includegraphics[width=\cw cm, height=\cw cm]{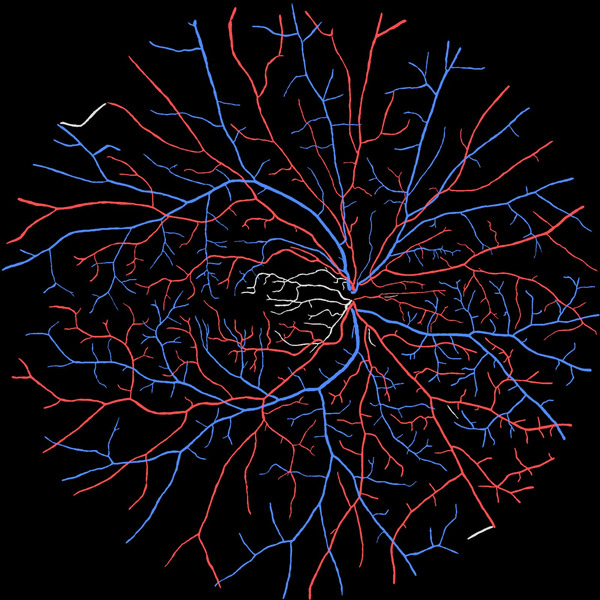}};
    \node[anchor=south west, inner sep=0pt] at (\xD, \yOne) {\includegraphics[width=\cw cm, height=\cw cm]{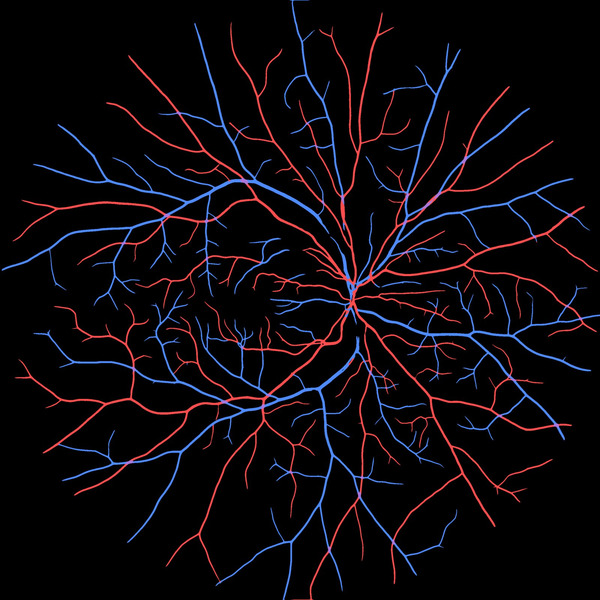}};

    \def\yTwo{-5.81}
    \draw[draw=awBorder, fill=awSlateLight, rounded corners=2.5pt, line width=0.5pt] (0, \yTwo) rectangle (\lw, {\yTwo + \cw});
    \node[anchor=west, align=left, inner sep=0pt, text width=3.02cm, font=\sffamily\scriptsize] at (0.24, {\yTwo + \cw/2}) {
      {\footnotesize\bfseries\color{awNavy} Near-Median}\\[0pt]
      {\color{awTeal}\textbf{Case \tcode{PU49}}}\\[1.5pt]
      Vessel Dice: 0.796\\
      2-px tol.\ Dice: 0.926\\
      clDice: 0.856\\[1.0pt]
      A/V Dice: 0.752 / 0.771\\
      Gated A/V: 94.8\%\\[1.0pt]
      Pred.\ disc $D$: 169.8~px
    };
    \node[anchor=south west, inner sep=0pt] at (\xA, \yTwo) {\includegraphics[width=\cw cm, height=\cw cm]{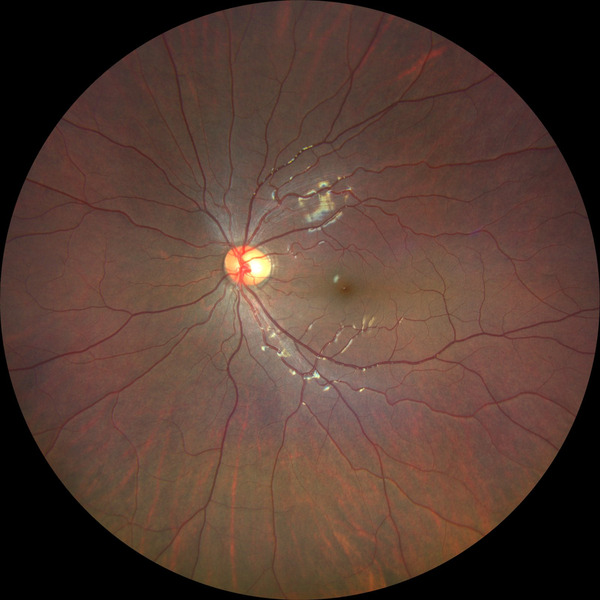}};
    \node[anchor=south west, inner sep=0pt] at (\xB, \yTwo) {\includegraphics[width=\cw cm, height=\cw cm]{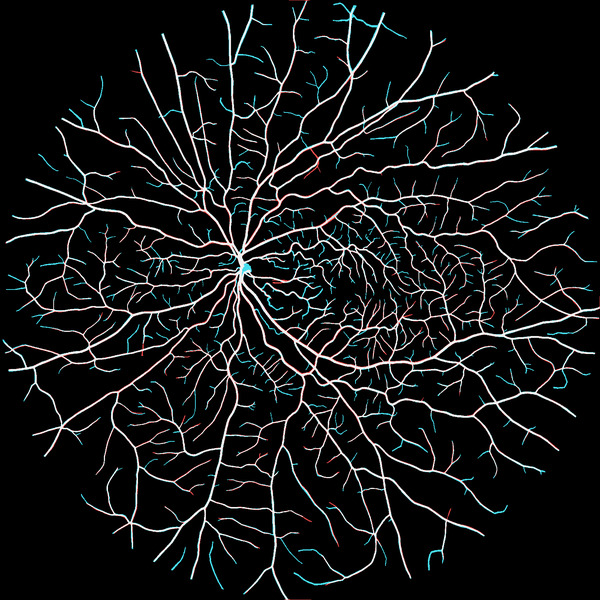}};
    \node[anchor=south west, inner sep=0pt] at (\xC, \yTwo) {\includegraphics[width=\cw cm, height=\cw cm]{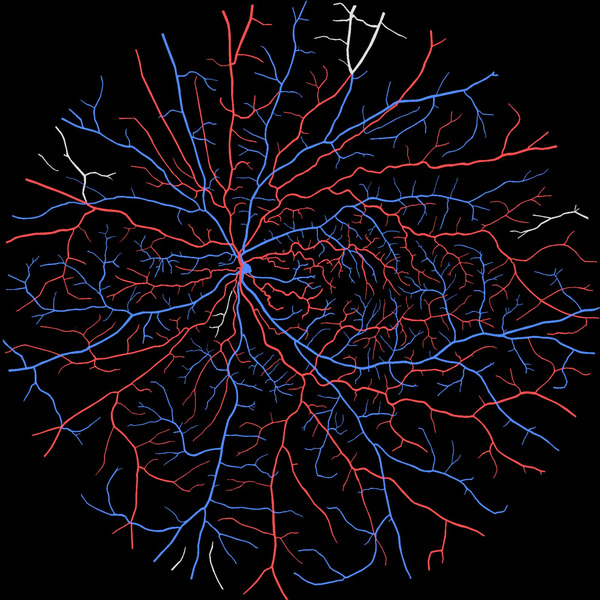}};
    \node[anchor=south west, inner sep=0pt] at (\xD, \yTwo) {\includegraphics[width=\cw cm, height=\cw cm]{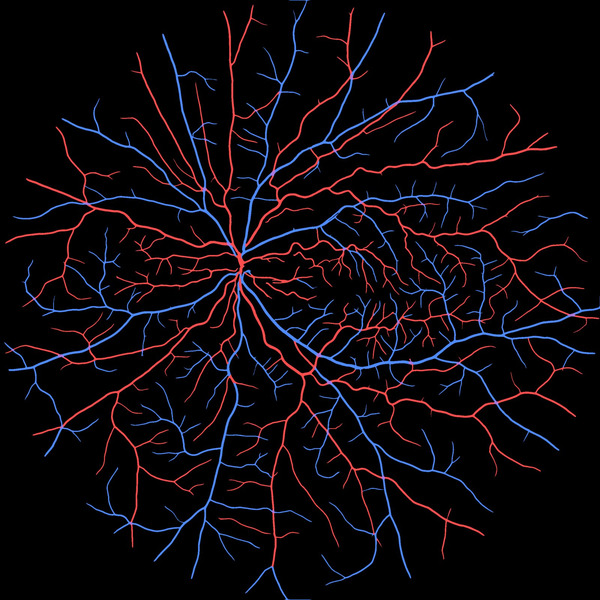}};

    \def\yThree{-8.73}
    \draw[draw=awBorder, fill=awSlateLight, rounded corners=2.5pt, line width=0.5pt] (0, \yThree) rectangle (\lw, {\yThree + \cw});
    \node[anchor=west, align=left, inner sep=0pt, text width=3.02cm, font=\sffamily\scriptsize] at (0.24, {\yThree + \cw/2}) {
      {\footnotesize\bfseries\color{awNavy} 75th Percentile}\\[0pt]
      {\color{awTeal}\textbf{Case \tcode{PU58}}}\\[1.5pt]
      Vessel Dice: 0.817\\
      2-px tol.\ Dice: 0.920\\
      clDice: 0.860\\[1.0pt]
      A/V Dice: 0.792 / 0.810\\
      Gated A/V: 96.0\%\\[1.0pt]
      Pred.\ disc $D$: 148.7~px
    };
    \node[anchor=south west, inner sep=0pt] at (\xA, \yThree) {\includegraphics[width=\cw cm, height=\cw cm]{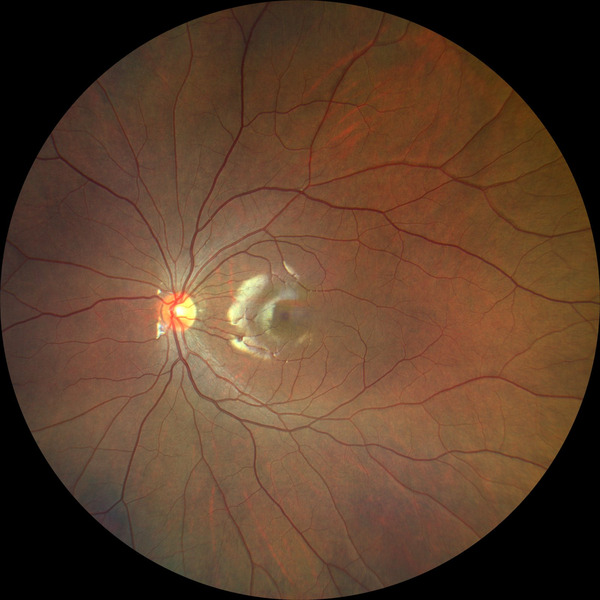}};
    \node[anchor=south west, inner sep=0pt] at (\xB, \yThree) {\includegraphics[width=\cw cm, height=\cw cm]{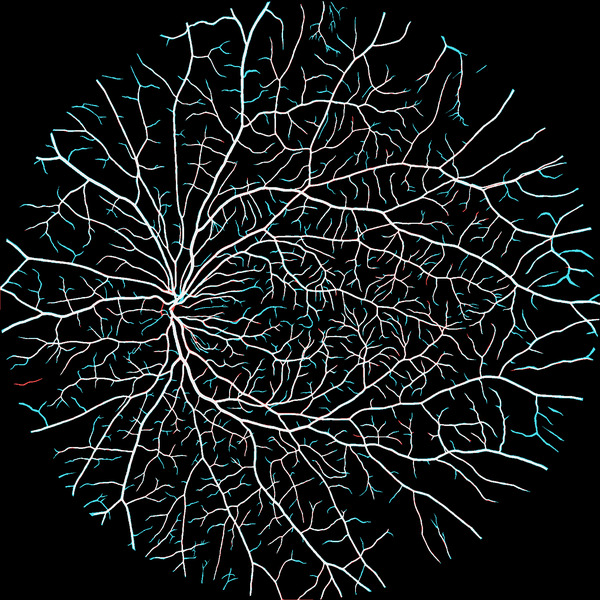}};
    \node[anchor=south west, inner sep=0pt] at (\xC, \yThree) {\includegraphics[width=\cw cm, height=\cw cm]{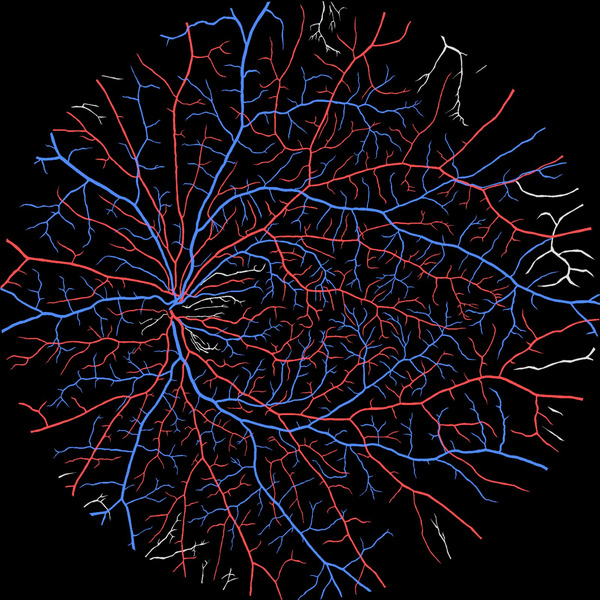}};
    \node[anchor=south west, inner sep=0pt] at (\xD, \yThree) {\includegraphics[width=\cw cm, height=\cw cm]{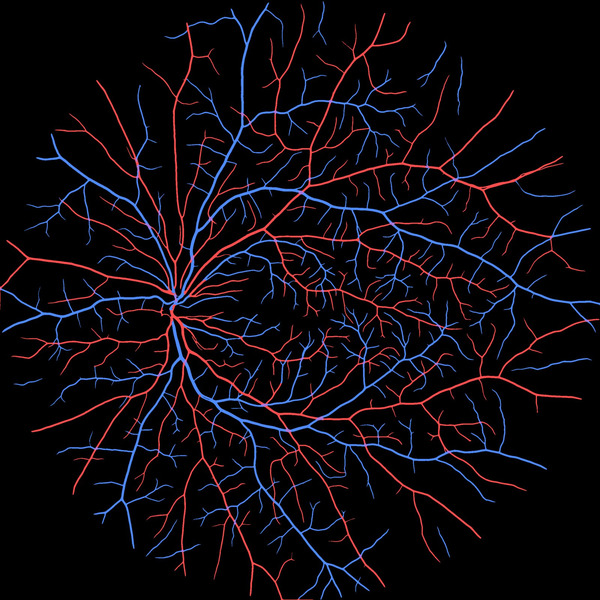}};

    \draw[draw=awBorder, fill=awSlateLight, rounded corners=1.8pt, line width=0.45pt] (0, -9.45) rectangle (\totw, -8.87);
    \def\yleg{-9.16}
    \node[anchor=west, inner sep=0pt, font=\sffamily\scriptsize\bfseries\color{awNavy}] (vlbl) at (0.20, \yleg) {Vessel error:};
    \node[anchor=west, fill=black!90, rounded corners=1.8pt, inner xsep=4.5pt, inner ysep=0pt, minimum height=0.40cm, font=\sffamily\scriptsize\color{white}] (vpill) at ([xshift=0.11cm]vlbl.east) {%
      {\color{white}\rule[0.05ex]{0.17cm}{0.12cm}}\hspace{2.2pt}Both (TP)\hspace{5.5pt}%
      {\color{red!75!white}\rule[0.05ex]{0.17cm}{0.12cm}}\hspace{2.2pt}Pred.\ only (FP)\hspace{5.5pt}%
      {\color{cyan!80!white}\rule[0.05ex]{0.17cm}{0.12cm}}\hspace{2.2pt}GT only (FN)%
    };
    \node[anchor=east, inner sep=0pt, font=\sffamily\scriptsize] (avleg) at ({\totw - 0.20}, \yleg) {%
      {\bfseries\color{awNavy}A/V:}\hspace{4.5pt}%
      {\color{awArtery}\rule[0.05ex]{0.17cm}{0.12cm}}\hspace{2.2pt}Artery\hspace{5pt}%
      {\color{awVein}\rule[0.05ex]{0.17cm}{0.12cm}}\hspace{2.2pt}Vein\hspace{5pt}%
      {\color{Violet!85}\rule[0.05ex]{0.17cm}{0.12cm}}\hspace{2.2pt}Crossing/uncertain\hspace{5pt}%
      {\setlength{\fboxsep}{0pt}\setlength{\fboxrule}{0.45pt}\raisebox{0.02ex}{\fcolorbox{awSlate!70}{white}{\rule{0pt}{0.105cm}\hspace{0.155cm}}}}\hspace{2.2pt}Unlabelled%
    };

    \def\yDiscHead{-9.92}
    \node[anchor=base west, inner sep=0pt, font=\sffamily\footnotesize\bfseries\color{awNavy}] at (0, \yDiscHead) {(b) Magnified Predicted Optic-Disc Segmentation (Six Illustrative Complete Detections)};
    \node[anchor=base east, inner sep=0pt, font=\sffamily\scriptsize\color{awSlate}] (discleg) at (\totw, \yDiscHead) {Pred.\ contour \& centroid};
    \draw[Dandelion!90!orange, line width=1.45pt] ([xshift=-0.20cm]discleg.base west) ++(0, 0.085) circle (0.08);
    \draw[awNavy, line width=0.8pt] (0, {\yDiscHead - 0.11}) -- (\totw, {\yDiscHead - 0.11});

    \def\dw{2.48}
    \def\yDiscBot{-12.59}
    \node[anchor=south west, inner sep=0pt, draw=awBorder, line width=0.45pt] at (0.00, \yDiscBot) {\includegraphics[width=\dw cm, height=\dw cm]{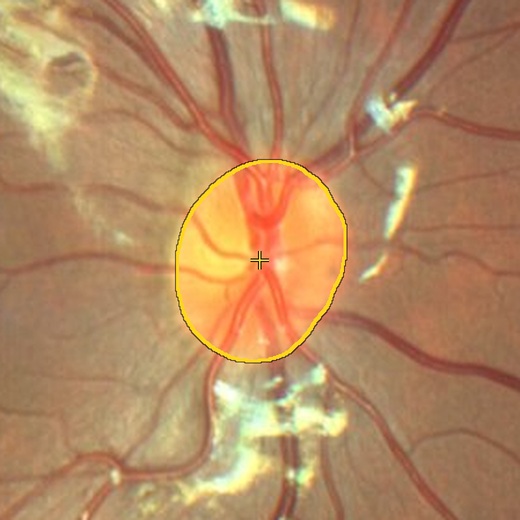}};
    \node[anchor=base, inner sep=0pt, font=\sffamily\scriptsize\color{awNavy}] at (1.24, {\yDiscBot - 0.28}) {\textbf{\tcode{PU32}} $\cdot$ $D{=}155.8$~px};
    \node[anchor=south west, inner sep=0pt, draw=awBorder, line width=0.45pt] at (2.68, \yDiscBot) {\includegraphics[width=\dw cm, height=\dw cm]{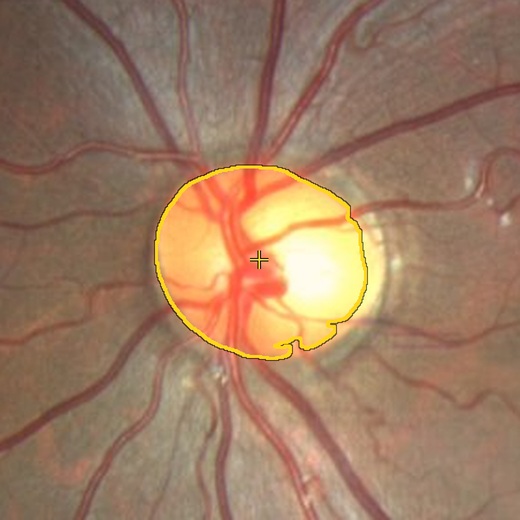}};
    \node[anchor=base, inner sep=0pt, font=\sffamily\scriptsize\color{awNavy}] at (3.92, {\yDiscBot - 0.28}) {\textbf{\tcode{PU49}} $\cdot$ $D{=}169.8$~px};
    \node[anchor=south west, inner sep=0pt, draw=awBorder, line width=0.45pt] at (5.36, \yDiscBot) {\includegraphics[width=\dw cm, height=\dw cm]{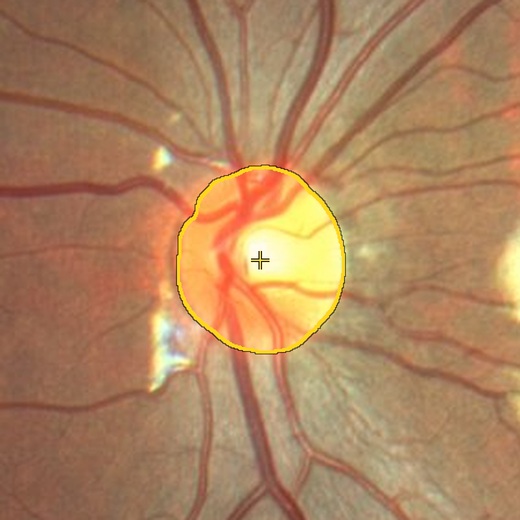}};
    \node[anchor=base, inner sep=0pt, font=\sffamily\scriptsize\color{awNavy}] at (6.60, {\yDiscBot - 0.28}) {\textbf{\tcode{PU58}} $\cdot$ $D{=}148.7$~px};
    \node[anchor=south west, inner sep=0pt, draw=awBorder, line width=0.45pt] at (8.04, \yDiscBot) {\includegraphics[width=\dw cm, height=\dw cm]{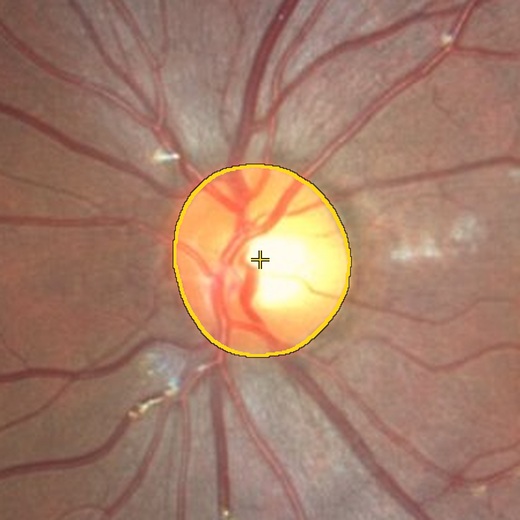}};
    \node[anchor=base, inner sep=0pt, font=\sffamily\scriptsize\color{awNavy}] at (9.28, {\yDiscBot - 0.28}) {\textbf{\tcode{PU01}} $\cdot$ $D{=}155.7$~px};
    \node[anchor=south west, inner sep=0pt, draw=awBorder, line width=0.45pt] at (10.72, \yDiscBot) {\includegraphics[width=\dw cm, height=\dw cm]{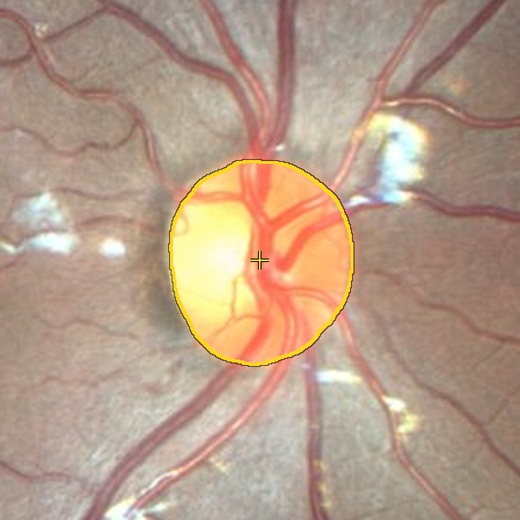}};
    \node[anchor=base, inner sep=0pt, font=\sffamily\scriptsize\color{awNavy}] at (11.96, {\yDiscBot - 0.28}) {\textbf{\tcode{PU14}} $\cdot$ $D{=}164.6$~px};
    \node[anchor=south west, inner sep=0pt, draw=awBorder, line width=0.45pt] at (13.40, \yDiscBot) {\includegraphics[width=\dw cm, height=\dw cm]{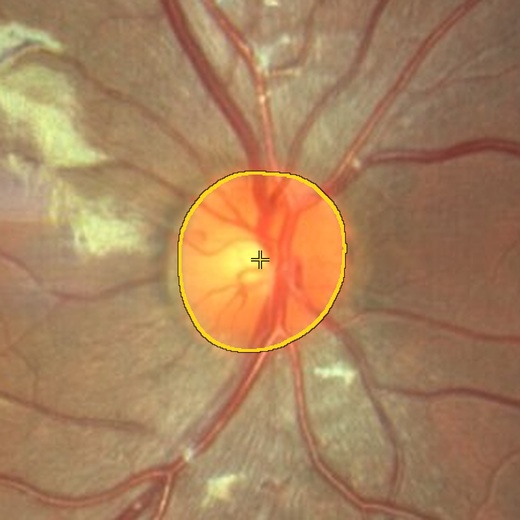}};
    \node[anchor=base, inner sep=0pt, font=\sffamily\scriptsize\color{awNavy}] at (14.64, {\yDiscBot - 0.28}) {\textbf{\tcode{PU60}} $\cdot$ $D{=}148.6$~px};
  \end{tikzpicture}%
  }
  \caption{Qualitative cross-device validation on Zeiss CLARUS \tcode{PUWF-AV}~\citep{zhao2026puwfav} (CC~BY~4.0, zero fine-tuning). \textbf{(a)}~Full-field vessel and A/V segmentations at the 25th percentile (\tcode{PU32}), near-median (\tcode{PU49}), and 75th percentile (\tcode{PU58}) of vessel Dice. \textbf{(b)}~Magnified $450{\times}450$~px crops of predicted optic-disc contours and centroids across six illustrative complete detections (\tcode{PU32}, \tcode{PU49}, \tcode{PU58}, \tcode{PU01} [median predicted disc diameter], \tcode{PU14}, \tcode{PU60}; working-grid $D$, no GT disc masks, 6 other eyes partial and \tcode{PU11} undetected; Table~\ref{tab:puwf}).}
  \label{fig:puwf_visual}
\end{figure}
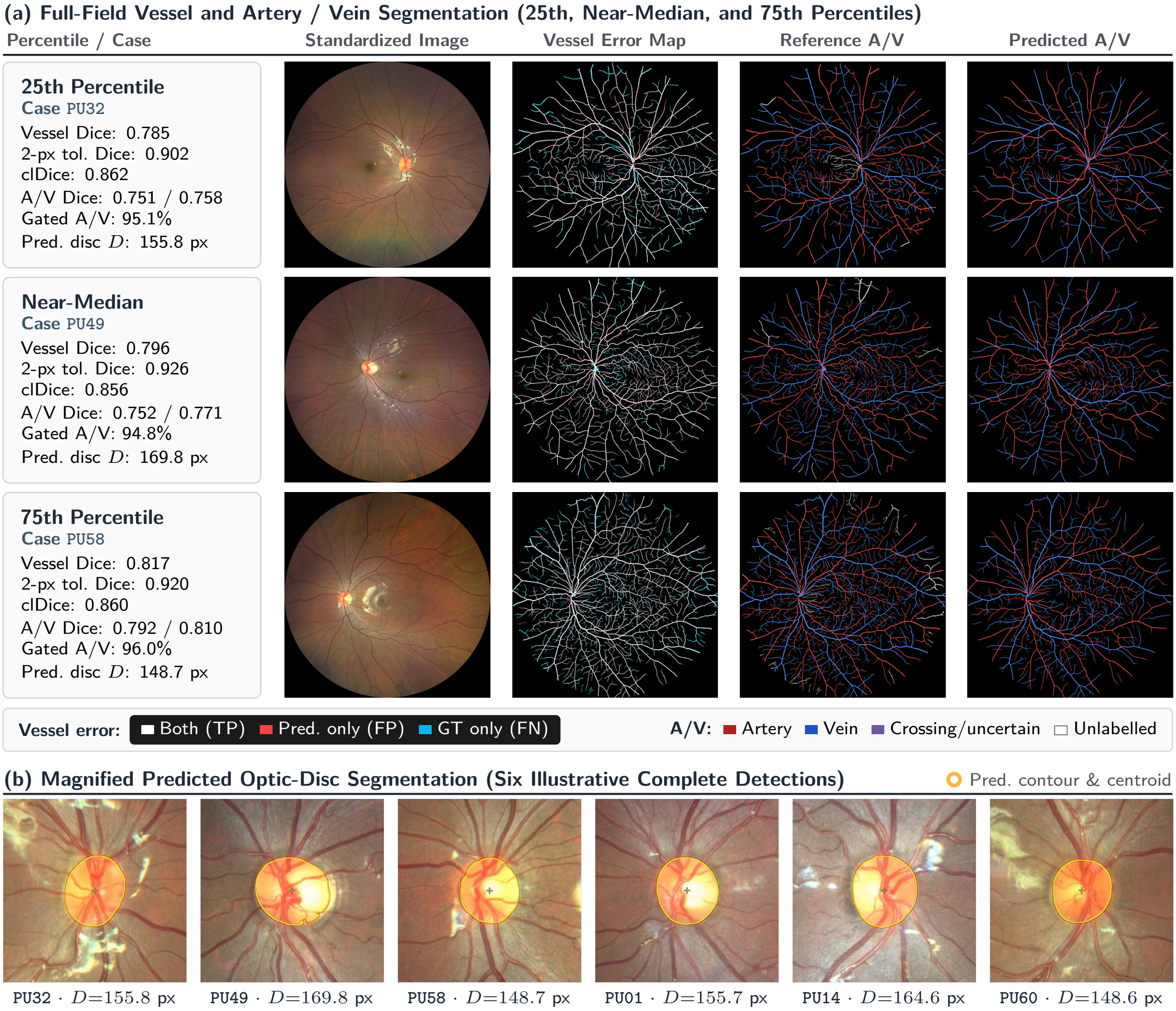

To evaluate cross-device generalization without fine-tuning, AutoMorph-Wide (trained exclusively on Optos pseudocolour scans) was tested on the independent public paediatric Zeiss CLARUS dataset \tcode{PUWF-AV}~\citep{zhao2026puwfav} ($n=60$ true-colour UWF images, native $3926\times 3926$~px, with pixel-level vessel and A/V annotations, CC~BY~4.0). \mbox{Table~\ref{tab:puwf}} and Figure~\ref{fig:puwf_quant} summarize quantitative accuracy on the $2560\times 2560$ working grid (unless marked as native resolution); Figure~\ref{fig:puwf_visual} displays qualitative segmentations at the 25th percentile, near-median, and 75th percentile of vessel Dice, plus magnified predicted optic-disc masks on six illustrative eyes with complete detections.

Despite shifts in both imaging device (red/green Optos SLO to true-colour Zeiss CLARUS) and age group (adult to paediatric), the pipeline achieved a strict vessel Dice of $0.799 \pm 0.025$ (IQR 0.785--0.817, range 0.737--0.840; $0.791 \pm 0.027$ mapped back to native resolution), a topology-preserving clDice~\citep{shit2021cldice} of $0.857 \pm 0.025$ (measuring skeleton-level continuity), and a 2-px tolerance Dice of $0.921 \pm 0.021$ (allowing up to 2~px boundary shift on the working grid). For A/V classification, pixel-level Dice reached 0.761 (arteries) and 0.778 (veins); gated A/V accuracy on ground-truth A/V pixels covered by the predicted vessel mask was 95.4\% (range 92.1\%--98.4\%), compared with 73.8\% overall A/V accuracy when missed vessels are counted as incorrect (65.9\% on annotated crossings). All 60 images passed automated quality screening (42 \emph{good}, 18 \emph{usable}, 0 \emph{bad}), and a non-empty optic-disc mask was produced on 59 of 60 scans (98.3\%; \tcode{PUWF-AV} lacks ground-truth disc masks, and 6 outputs were partial as noted in Table~\ref{tab:puwf}).

\begin{table}[htbp]
  \centering
  \caption{Cross-device external validation on Zeiss CLARUS \tcode{PUWF-AV} ($n=60$, zero fine-tuning, mean $\pm$ SD).}
  \label{tab:puwf}
  \footnotesize
  \renewcommand{\arraystretch}{1.02}
  \begin{tabularx}{\linewidth}{@{}L{2.10cm}L{4.15cm}C{2.45cm}Y@{}}
    \toprule
    \textbf{Task} & \textbf{Metric} & \textbf{Mean $\pm$ SD} & \textbf{Additional Summary / Note} \\
    \midrule
    Binary vessel & Strict Dice (working grid) & 0.799 $\pm$ 0.025 & Median 0.799 (IQR 0.785--0.817; range 0.737--0.840). \\
    \rowseptight
    Binary vessel & Strict Dice (native resolution) & 0.791 $\pm$ 0.027 & Mapped back to original $3926{\times}3926$~px grid. \\
    \rowseptight
    Binary vessel & 2-px tolerance Dice & 0.921 $\pm$ 0.021 & Allows up to 2~px boundary shift on working grid. \\
    \rowseptight
    Binary vessel & clDice (topology) & 0.857 $\pm$ 0.025 & Skeleton-level continuity across vessels~\citep{shit2021cldice}. \\
    \rowseptight
    Binary vessel & Precision / Sensitivity & 0.840 / 0.766 & $\pm 0.059$ precision; $\pm 0.048$ sensitivity. \\
    \rowseptight
    Binary vessel & ROC AUC\textsuperscript{*} & 0.971 $\pm$ 0.010 & On continuous vessel probability map. \\
    \midrule
    Artery / vein & Artery / Vein Dice & 0.761 / 0.778 & $\pm 0.031$ artery; $\pm 0.028$ vein (pooled 0.761 / 0.778). \\
    \rowseptight
    Artery / vein & Overall A/V accuracy & 0.738 $\pm$ 0.047 & Pooled 0.734 (missed vessels counted incorrect). \\
    \rowseptight
    Artery / vein & Gated A/V accuracy\textsuperscript{$\dagger$} & 0.954 $\pm$ 0.012 & Pooled 0.955; median 0.955 (IQR 0.945--0.963). \\
    \rowseptight
    Artery / vein & Artery / vein sensitivity & 0.741 / 0.735 & $\pm 0.049$ artery; $\pm 0.047$ vein. \\
    \rowseptight
    Artery / vein & Crossing accuracy & 0.659 $\pm$ 0.026 & On annotated arteriovenous crossings. \\
    \midrule
    Descriptive\textsuperscript{$\ddagger$} & Optic-disc detection & 59 / 60 (98.3\%) & Med.\ $D{=}155.7$~px (IQR 147.1--160.2; area 19,039~px\textsuperscript{2}). \\
    \rowseptight
    Descriptive\textsuperscript{$\ddagger$} & Automated quality grades & 42 / 18 / 0 & 42 \emph{good}, 18 \emph{usable}, 0 \emph{bad} (all accepted). \\
    \bottomrule
  \end{tabularx}
  \vspace{1pt}\par
  {\raggedright\scriptsize \textsuperscript{*}Scored across the full $2560\times 2560$ canvas including circular black border background, which inflates ROC AUC via easy true negatives (vessel Dice is unaffected: 0.799 with or without border masking). \textsuperscript{$\dagger$}Share of ground-truth A/V pixels covered by the predicted vessel mask receiving the correct artery or vein label (crossing/uncertain counted incorrect); ``pooled'' sums pixel counts across all 60 images before dividing. \textsuperscript{$\ddagger$}Median working-grid $D$ and area over the 59 detected discs; no ground-truth disc or quality labels exist in \tcode{PUWF-AV} (6 partial, $<12{,}000$~px\textsuperscript{2}; \tcode{PU11} undetected).\par}
\end{table}

\FloatBarrier
\section{Repeatability}
\label{sec:repeatability}

Across $200^\circ$ Optos UWF imaging, 37,130 unique eyes (28,991 patients; 104,492 gradable images rated \emph{good} or \emph{usable} by automated quality grading; 59,144 consecutive same-day, same-protocol pairs) supported repeatability evaluation. Same-day repeats were predominantly intra-session ($>93\%$ within 5~min; $\sim$82\% within 60~s; median fovea shift $\sim$15--18~px on the native $4000\times 4000$ Optos grid, with $\sim$4\% steered peripheral captures $>300$~px). Separate one-pair-per-eye analyses evaluated 252 AutoMorph-Wide vascular features spanning all seven zones (\tcode{B}, \tcode{C}, $C_{\text{out}}$, \tcode{P1}--\tcode{P3}, and \tcode{W}; Table~\ref{tab:repeatability}).

\begin{itemize}[leftmargin=1.15em, itemsep=1.2pt, topsep=1.8pt, parsep=0pt]

\item \textbf{Overall same-day repeatability:} In the primary same-day \emph{good--good} cohort (both scans graded \emph{good}; 10,135 eyes, 8,575 patients), repeatability across all 252 features was moderate to excellent~\citep{koo2016guideline}, with median ICC(1,1) of 0.783 (IQR 0.727--0.835; median Spearman $\rho = 0.789$; 162/252 features $\ge 0.75$ and 107/252 $\ge 0.80$). In the strictly centred same-device subset (2~scans/day and fovea shift $\le 100$~px on the native Optos grid; 7,403 eyes, 6,517 patients), median ICC reached 0.806 (IQR 0.745--0.854; 185/252 $\ge 0.75$ and 133/252 $\ge 0.80$). Sensitivity analyses using all consecutive pairs, one pair per eye, and one pair per patient agreed within $\pm 0.01$~ICC.

\item \textbf{Central-to-peripheral total-vessel reliability:} Across these same-day \emph{good--good} cohorts (10,135 primary / 7,403 strictly centred eyes), total-vessel agreement was highest for whole-image (\tcode{W}) distance tortuosity (\tcode{C05}; ICC 0.916; within-subject coefficient of variation, wCV, 0.1\%, low because ratios cluster near~1; 0.919 strictly centred) and whole-image (\tcode{W}) excess-length density (\tcode{S04}; ICC 0.920 / 0.925), followed by regional total-vessel area density (\tcode{C02}) across zones \tcode{B}--\tcode{P3} (ICC 0.856--0.889; up to 0.904 in strictly centred \tcode{P1}; wCV rising outward from 5.0\% in \tcode{C} to 15.1\% in \tcode{P3} as peripheral vasculature becomes sparser), total-vessel average width (\tcode{C04}) in zones \tcode{C} and \tcode{W} (ICC 0.845--0.856; 0.861--0.872 strictly centred; wCV 1.6\%--2.1\%), and regional mean absolute curvature (\tcode{S04}) rank consistency across zones \tcode{C} and \tcode{P1}--\tcode{P3} (Spearman $\rho = 0.871$--0.904; whole-image \tcode{W} ICC 0.855).

\item \textbf{Greater calibre stability in zone~\tcode{C} than zone~\tcode{B}:} Among same-day \emph{good--good} pairs with measurable central arterial/venous calibre (\tcode{C06}; 9,828--9,835 eyes in zone~\tcode{C}; 8,701--9,796 in zone~\tcode{B}), Knudtson summaries showed low within-subject variation and consistently higher repeatability in zone~\tcode{C} (arterial CRAE ICC 0.832, wCV 3.0\%; venous CRVE ICC 0.862, wCV 3.3\%; 0.848 / 0.878 strictly centred) than in the narrower conventional zone~\tcode{B} (CRAE 0.806, CRVE 0.809; wCV 3.3\%--3.6\%), benefiting from broader vessel-segment coverage.

\item \textbf{Inter-device, separate-visit, and rendering stability:} In same-day pairs acquired on different physical Optos devices (1,961 gradable eyes, including 751 \emph{good--good} eyes), \emph{good--good} total-vessel repeatability remained strong (\tcode{C}/\tcode{P2} \tcode{C02} density ICC 0.843 / 0.818; whole-image tortuosity 0.908); between P200DTx and P200TE devices ($n=153$ gradable pairs), mean bias stayed within $\pm 0.5\%$ for CRAE, vessel width, and \tcode{P2} density, and was $+1.3\%$ for zone~\tcode{C} density. Across short-interval separate visits, \emph{good--good} agreement remained stable both at 1--7~days (420 eyes; \tcode{C}--\tcode{P3} total-vessel area density ICC 0.826--0.860; whole-image tortuosity 0.897; zone~\tcode{C} average width 0.818) and at 8--30~days (2,315 eyes; 252-feature median ICC 0.759; \tcode{C}--\tcode{P3} total-vessel area density 0.817--0.857; whole-image tortuosity 0.911). In same-second RG--RGB colour-rendering exports (11,741 gradable eyes, including 6,361 \emph{good--good} eyes), \emph{good--good} consistency was high (median ICC 0.843; median Spearman $\rho = 0.868$).
\end{itemize}

\vspace{-2pt}
\begin{table}[htbp]
  \centering
  \caption{Scan--rescan repeatability across separate one-pair-per-eye \emph{good--good} cohorts and key feature groups.}
  \label{tab:repeatability}
  \footnotesize
  \renewcommand{\arraystretch}{0.99}
  \newcommand{\rsep}{\arrayrulecolor{awBorder}\specialrule{0.32pt}{1.05pt}{1.05pt}\arrayrulecolor{black}}
  \begin{tabularx}{\linewidth}{@{}L{5.95cm}L{3.55cm}C{4.70cm}>{\centering\arraybackslash}X@{}}
    \toprule
    \textbf{Evaluation / Feature Group} & \textbf{Cohort / Scope} & \textbf{ICC(1,1) (or $\rho$)} & \textbf{wCV} \\
    \midrule
    Same-day \emph{good--good} (primary) & 10,135 eyes (252 feat.) & 0.783 (IQR 0.727--0.835; $\rho{=}0.789$) & --- \\
    \rsep
    Same-day \emph{good--good} (strict centring) & 7,403 eyes (252 feat.) & 0.806 (IQR 0.745--0.854) & --- \\
    \rsep
    Same-capture RG--RGB rendering & 6,361 eyes (252 feat.) & 0.843 (median; $\rho{=}0.868$) & --- \\
    \rsep
    Separate visits (8--30~days) & 2,315 eyes (252 feat.) & 0.759 (median) & --- \\
    \midrule
    Whole-image excess-length density (\tcode{S04}, T) & Primary / strict, \tcode{W} & 0.920 / 0.925 & --- \\
    \rsep
    Whole-image distance tortuosity (\tcode{C05}, T) & Primary / strict, \tcode{W} & 0.916 / 0.919 & 0.1\% \\
    \rsep
    Regional vessel area density (\tcode{C02}, \tcode{B}--\tcode{P3}, T) & Primary (strict \tcode{P1}: 0.904) & 0.856--0.889 & 5.0\%--15.1\% \\
    \rsep
    Total-vessel average width (\tcode{C04}, \tcode{C} / \tcode{W}) & Primary / strict & 0.845--0.856 / 0.861--0.872 & 1.6\%--2.1\% \\
    \rsep
    Mean absolute curvature (\tcode{S04}, \tcode{C}, \tcode{P1}--\tcode{P3}) & Primary, T (zone \tcode{W} ICC) & $\rho{=}0.871$--0.904 (0.855) & --- \\
    \rsep
    Knudtson calibre, zone~\tcode{C} (CRAE / CRVE) & Primary / strict (\tcode{C06}) & 0.832 / 0.862 (0.848 / 0.878) & 3.0\% / 3.3\% \\
    \rsep
    Knudtson calibre, zone~\tcode{B} (CRAE / CRVE) & Primary (\tcode{C06}) & 0.806 / 0.809 & 3.3\%--3.6\% \\
    \midrule
    Inter-device vessel area density (\tcode{C02}, \tcode{C} / \tcode{P2}) & 751 \emph{good--good} eyes & 0.843 / 0.818 & --- \\
    \rsep
    Inter-device whole-image tortuosity (\tcode{W}, T) & 751 \emph{good--good} eyes & 0.908 & --- \\
    \rsep
    Separate visits, 1--7~days (\tcode{C}--\tcode{P3} \tcode{C02} / \tcode{W} \tcode{C05}) & 420 \emph{good--good} eyes & 0.826--0.860 / 0.897 & --- \\
    \bottomrule
  \end{tabularx}
  \vspace{2pt}\par
  {\raggedright\scriptsize T: total vasculature. Dashes (---): wCV not reported. wCV: within-subject coefficient of variation.\par}
\end{table}

\FloatBarrier
\clearpage
\section*{Authors}

{\small\setstretch{1.05}
\noindent Yiqun~Lin\textsuperscript{1,2},
Rim~Kyung~Hong\textsuperscript{3},
Yangxu~Tao\textsuperscript{4},
Juexue~Wang\textsuperscript{4},
Yuhang~Yang\textsuperscript{4},
Xinyi~Hu\textsuperscript{4},
Jee~Eun~Lee\textsuperscript{5},
Moonsu~Kim\textsuperscript{3},
Yeon~Hee~Choi\textsuperscript{3},
Jiaoyue~Dong\textsuperscript{4},
Rui~Fang\textsuperscript{4},
Shanshan~Wang\textsuperscript{4},
Haibo~Wang\textsuperscript{4},
Hyunmin~Kim\textsuperscript{1},
Sunjin~Hwang\textsuperscript{3},
Li~Dong\textsuperscript{4},
Yukun~Zhou\textsuperscript{1,2}

\vspace{4pt}
{\footnotesize\color{awSlate}\setstretch{1.00}
\noindent\textsuperscript{1}Institute of Ophthalmology, University College London, London, UK\\
\textsuperscript{2}Hawkes Institute, University College London, London, UK\\
\textsuperscript{3}Department of Ophthalmology, Hanyang University College of Medicine, Hanyang University Guri Hospital, Guri, Republic of Korea\\
\textsuperscript{4}Beijing Tongren Eye Center, Medical Artificial Intelligence Research and Verification Key Laboratory of the Ministry of Industry and Information Technology, Beijing Key Laboratory of Intelligent Diagnosis, Treatment and Prevention of Blinding Eye Diseases, Beijing Tongren Hospital, Capital Medical University, Beijing, China\\
\textsuperscript{5}Department of Ophthalmology, Kim's Eye Hospital, Seoul, Republic of Korea\par}
}

\section*{Contributions}

{\small\setstretch{1.02}
\noindent\textbf{Project Supervision:}
Yukun~Zhou

\vspace{1.5pt}
\noindent\textbf{Annotation Workflow and Platform Development:}
Yiqun~Lin, Yukun~Zhou

\vspace{1.5pt}
\noindent\textbf{AutoMorph-Wide Pipeline and Software Development:}
Yiqun~Lin, Yukun~Zhou

\vspace{1.5pt}
\noindent\textbf{Empirical Evaluation and Report Writing:}
Yiqun~Lin, Yukun~Zhou

\vspace{1.5pt}
\noindent\textbf{Clinical Annotation Coordination:}
Li~Dong, Sunjin~Hwang

\vspace{1.5pt}
\noindent\textbf{UWF Retinal Vascular Annotation and Image-Quality Grading:}
Li~Dong, Sunjin~Hwang, Hyunmin~Kim, Rim~Kyung~Hong, Yangxu~Tao, Juexue~Wang, Yuhang~Yang, Xinyi~Hu, Jee~Eun~Lee, Moonsu~Kim, Yeon~Hee~Choi, Jiaoyue~Dong, Rui~Fang, Shanshan~Wang, Haibo~Wang\par
}

\vspace{4pt}
{\color{awBorder}\hrule height 0.4pt}
\vspace{2pt}

{\setstretch{0.96}
\titlespacing*{\section}{0pt}{6pt}{3pt}
\renewcommand{\bibfont}{\footnotesize}
\setlength{\bibsep}{1.2pt plus 0.3pt}

}


\begin{thebibliography}{15}
\providecommand{\natexlab}[1]{#1}
\providecommand{\url}[1]{\texttt{#1}}
\expandafter\ifx\csname urlstyle\endcsname\relax
  \providecommand{\doi}[1]{doi: #1}\else
  \providecommand{\doi}{doi: \begingroup \urlstyle{rm}\Url}\fi

\bibitem[Quinn et~al.(2019)Quinn, Csincsik, Flynn, Curcio, Kiss, Sadda, Hogg, Peto, and Lengyel]{quinn2019peripheral}
Nicola Quinn, Lajos Csincsik, Erin Flynn, Christine~A. Curcio, Szilard Kiss, SriniVas~R. Sadda, Ruth Hogg, Tunde Peto, and Imre Lengyel.
\newblock The clinical relevance of visualising the peripheral retina.
\newblock \emph{Progress in Retinal and Eye Research}, 68:\penalty0 83--109, 2019.
\newblock \doi{10.1016/j.preteyeres.2018.10.001}.

\bibitem[Silva et~al.(2015)Silva, Cavallerano, Haddad, Kwak, Dyer, Omar, Shikari, Aiello, Sun, and Aiello]{silva2015peripheral}
Paolo~S. Silva, Jerry~D. Cavallerano, Nadia M.~N. Haddad, Hyewon Kwak, Kathryn~H. Dyer, Amr~F. Omar, Hasanain Shikari, Lloyd~M. Aiello, Jennifer~K. Sun, and Lloyd~Paul Aiello.
\newblock Peripheral lesions identified on ultrawide field imaging predict increased risk of diabetic retinopathy progression over 4 years.
\newblock \emph{Ophthalmology}, 122\penalty0 (5):\penalty0 949--956, 2015.
\newblock \doi{10.1016/j.ophtha.2015.01.008}.

\bibitem[Marcus et~al.(2022)Marcus, Silva, Liu, Aiello, Antoszyk, Elman, Friedman, Glassman, Googe, Jampol, Martin, Melia, Preston, Wykoff, and Sun]{marcus2022protocolaa}
Dennis~M. Marcus, Paolo~S. Silva, Danni Liu, Lloyd~Paul Aiello, Andrew Antoszyk, Michael Elman, Scott Friedman, Adam~R. Glassman, Joseph~M. Googe, Lee~Merrill Jampol, Daniel~F. Martin, Michele Melia, Carin~M. Preston, Charles~C. Wykoff, and Jennifer~K. Sun.
\newblock Association of predominantly peripheral lesions on ultra-widefield imaging and the risk of diabetic retinopathy worsening over time.
\newblock \emph{JAMA Ophthalmology}, 140\penalty0 (10):\penalty0 946--954, 2022.
\newblock \doi{10.1001/jamaophthalmol.2022.3131}.

\bibitem[Csincsik et~al.(2018)Csincsik, MacGillivray, Flynn, Pellegrini, Papanastasiou, Barzegar-Befroei, Csutak, Bird, Ritchie, Peto, and Lengyel]{csincsik2018peripheral}
Lajos Csincsik, Thomas~J. MacGillivray, Erin Flynn, Enrico Pellegrini, Giorgos Papanastasiou, Neda Barzegar-Befroei, Adrienne Csutak, Alan~C. Bird, Craig~W. Ritchie, Tunde Peto, and Imre Lengyel.
\newblock Peripheral retinal imaging biomarkers for {Alzheimer}'s disease: A pilot study.
\newblock \emph{Ophthalmic Research}, 59\penalty0 (4):\penalty0 182--192, 2018.
\newblock \doi{10.1159/000487053}.

\bibitem[Joseph et~al.(2024)Joseph, Haystead, Robbins, Threlfall, MacGillivray, Stinnett, Grewal, and Fekrat]{joseph2024uwf}
Suzanna Joseph, Alice Haystead, Cason~B. Robbins, Adam Threlfall, Tom~J. MacGillivray, Sandra Stinnett, Dilraj~S. Grewal, and Sharon Fekrat.
\newblock Analysis of the retinal and choroidal vasculature using ultrawidefield fundus imaging in mild cognitive impairment and normal cognition.
\newblock \emph{Ophthalmology Science}, 4\penalty0 (4):\penalty0 100480, 2024.
\newblock \doi{10.1016/j.xops.2024.100480}.

\bibitem[Robertson et~al.(2020)Robertson, Fleming, Williams, Trucco, Quinn, Hogg, McKay, Kee, Young, Pellegrini, Newby, van Beek, Peto, Dhillon, van Hemert, and MacGillivray]{robertson2020uwf}
Gavin Robertson, Alan Fleming, Michelle~C. Williams, Emanuele Trucco, Nicola Quinn, Ruth Hogg, Gareth~J. McKay, Frank Kee, Ian Young, Emiliano Pellegrini, David~E. Newby, Eelco J.~R. van Beek, Tunde Peto, Baljean Dhillon, Jan van Hemert, and Tom~J. MacGillivray.
\newblock Association between hypertension and retinal vascular features in ultra-widefield fundus imaging.
\newblock \emph{Open Heart}, 7\penalty0 (1):\penalty0 e001124, 2020.
\newblock \doi{10.1136/openhrt-2019-001124}.

\bibitem[Wang et~al.(2026)Wang, Yang, Wang, Sun, Jin, Peng, and Feng]{wang2026uwf}
Xinyue Wang, Xinyue Yang, Yuwei Wang, Zhenzhen Sun, Qi~Jin, Yuanyuan Peng, and Lixia Feng.
\newblock Deep learning-based automated segmentation of ultra-widefield retinal vasculature for cardiometabolic disease association analysis.
\newblock \emph{IEEE Journal of Biomedical and Health Informatics}, 2026.
\newblock \doi{10.1109/JBHI.2026.3720335}.
\newblock Online ahead of print.

\bibitem[Zhou et~al.(2022)Zhou, Wagner, Chia, Zhao, Woodward-Court, Xu, Struyven, Alexander, and Keane]{zhou2022automorph}
Yukun Zhou, Siegfried~K. Wagner, Mark~A. Chia, An~Zhao, Peter Woodward-Court, Moucheng Xu, Robbert Struyven, Daniel~C. Alexander, and Pearse~A. Keane.
\newblock {AutoMorph}: Automated retinal vascular morphology quantification via a deep learning pipeline.
\newblock \emph{Translational Vision Science \& Technology}, 11\penalty0 (7):\penalty0 12, 2022.
\newblock \doi{10.1167/tvst.11.7.12}.

\bibitem[He et~al.(2024{\natexlab{a}})He, Ye, Xie, Shen, Yang, Zhong, Guan, Zhou, Wu, and Shen]{he2024uwf700}
Shihao He, Xin Ye, Wanqing Xie, Yihao Shen, Shanshan Yang, Xinyu Zhong, Haiying Guan, Xin Zhou, Jian Wu, and Lijun Shen.
\newblock Open ultrawidefield fundus image dataset with disease diagnosis and clinical image quality assessment.
\newblock \emph{Scientific Data}, 11:\penalty0 1251, 2024{\natexlab{a}}.
\newblock \doi{10.1038/s41597-024-04113-2}.

\bibitem[He et~al.(2024{\natexlab{b}})He, Ye, and Shen]{he2024uwf700data}
Shihao He, Xin Ye, and Lijun Shen.
\newblock Open ultrawidefield fundus image dataset with disease diagnosis and clinical image quality assessment.
\newblock figshare Dataset, 2024{\natexlab{b}}.
\newblock Licensed under CC BY 4.0.

\bibitem[Knudtson et~al.(2003)Knudtson, Lee, Hubbard, Wong, Klein, and Klein]{knudtson2003revised}
Michael~D. Knudtson, Kristine~E. Lee, Larry~D. Hubbard, Tien~Yin Wong, Ronald Klein, and Barbara E.~K. Klein.
\newblock Revised formulas for summarizing retinal vessel diameters.
\newblock \emph{Current Eye Research}, 27\penalty0 (3):\penalty0 143--149, 2003.
\newblock \doi{10.1076/ceyr.27.3.143.16049}.

\bibitem[Hubbard et~al.(1999)Hubbard, Brothers, King, Clegg, Klein, Cooper, Sharrett, Davis, and Cai]{hubbard1999methods}
Larry~D. Hubbard, Rosemary~J. Brothers, William~N. King, Limin~X. Clegg, Ronald Klein, Lawton~S. Cooper, A.~Richey Sharrett, Matthew~D. Davis, and Jianwen Cai.
\newblock Methods for evaluation of retinal microvascular abnormalities associated with hypertension/sclerosis in the {Atherosclerosis Risk in Communities Study}.
\newblock \emph{Ophthalmology}, 106\penalty0 (12):\penalty0 2269--2280, 1999.
\newblock \doi{10.1016/S0161-6420(99)90525-0}.

\bibitem[Zhao et~al.(2026)Zhao, Wang, Mao, Yong, Wu, Cao, Zhou, Xu, Zhu, Gu, Lin, Hu, Li, Zong, Du, and Liu]{zhao2026puwfav}
C.~Zhao, Z.~Wang, S.~Mao, Z.~Yong, H.~Wu, M.~Cao, H.~Zhou, W.~Xu, H.~Zhu, Y.~Gu, Y.~Lin, Z.~Hu, J.~Li, Y.~Zong, J.~Du, and H.~Liu.
\newblock A pediatric ultra-widefield fundus image dataset for artery-vein segmentation.
\newblock \emph{Scientific Data}, 2026.
\newblock \doi{10.1038/s41597-026-08342-5}.
\newblock Dataset available via figshare (doi:10.6084/m9.figshare.32509329, CC BY 4.0).

\bibitem[Shit et~al.(2021)Shit, Paetzold, Sekuboyina, Ezhov, Unger, Zhylka, Pluim, Bauer, and Menze]{shit2021cldice}
Suprosanna Shit, Johannes~C. Paetzold, Anjany Sekuboyina, Ivan Ezhov, Alexander Unger, Andrey Zhylka, Josien P.~W. Pluim, Ulrich Bauer, and Bjoern~H. Menze.
\newblock {clDice} -- a novel topology-preserving loss function for tubular structure segmentation.
\newblock In \emph{Proceedings of the IEEE/CVF Conference on Computer Vision and Pattern Recognition (CVPR)}, pages 16555--16564, 2021.
\newblock \doi{10.1109/CVPR46437.2021.01629}.

\bibitem[Koo and Li(2016)]{koo2016guideline}
Terry~K. Koo and Mae~Y. Li.
\newblock A guideline of selecting and reporting intraclass correlation coefficients for reliability research.
\newblock \emph{Journal of Chiropractic Medicine}, 15\penalty0 (2):\penalty0 155--163, 2016.
\newblock \doi{10.1016/j.jcm.2016.02.012}.

\end{thebibliography}
\end{document}